\PassOptionsToPackage{table}{xcolor}
\documentclass[11pt,a4paper]{article}
\usepackage[acceptedWithA]{tacl2021v1}
\usepackage{times}
\usepackage{latexsym}
\usepackage[T1]{fontenc}
\usepackage[utf8]{inputenc}
\usepackage{microtype}
\usepackage{booktabs,array,graphicx,amsmath,amssymb,xcolor,colortbl,longtable,tikz}
\usepackage{mathtools}
\usepackage[only,llbracket,rrbracket]{stmaryrd}
\usepackage{fvextra}
\usepackage{algorithm}
\usepackage{algpseudocode}
\DeclareMathSizes{9.1}{9.1}{6}{5}
\newcommand{\tablefont}{\fontsize{9.1}{10.7}\selectfont\def\yes{YES}\def\no{NO}}

\newcommand{\yes}{\textsc{yes}}
\newcommand{\no}{\textsc{no}}
\newcommand{\Qp}{Q^{+}}
\newcommand{\Qm}{Q^{-}}

\definecolor{rulecol}{HTML}{29638A}
\definecolor{casecol}{HTML}{AD823C}
\definecolor{rulebg}{HTML}{E1ECF5}
\definecolor{casebg}{HTML}{F8EDDC}
\definecolor{qbg}{HTML}{E3E6EA}
\definecolor{relbg}{HTML}{E1ECF5}
\definecolor{passcol}{HTML}{232930}
\definecolor{heatI}{HTML}{7AA9CB}
\definecolor{heatA}{HTML}{DFB670}

\DeclareRobustCommand{\pass}{\makebox[6pt]{\tikz[baseline=-0.65ex]\fill[passcol] (0,0) circle (1.7pt);}}
\DeclareRobustCommand{\fail}{\makebox[6pt]{\tikz[baseline=-0.65ex]\draw[black!45,line width=0.55pt] (0,0) circle (1.5pt);}}
\DeclareRobustCommand{\half}{\makebox[6pt]{\tikz[baseline=-0.65ex]{\fill[passcol] (0,-1.55pt) arc (-90:90:1.55pt) -- cycle;\draw[passcol,line width=0.55pt] (0,0) circle (1.55pt);}}}

\usepackage{xcolor}
\usepackage{tcolorbox}

\definecolor{crimson}{HTML}{DC143C}
\definecolor{sapphire}{HTML}{0F52BA}
\definecolor{teal}{HTML}{00796B}
\definecolor{black}{HTML}{000000}

\definecolor{appendixnavy}{HTML}{232930}
\definecolor{appendixyellow}{HTML}{E1ECF5}
\newsavebox{\promptboxcontent}
\newenvironment{promptbox}[1]{%
  \par\medskip\noindent
  \begin{lrbox}{\promptboxcontent}\begin{minipage}{\dimexpr\linewidth-12pt\relax}
  \smallskip\colorbox{appendixyellow}{\strut\tablefont\bfseries\color{appendixnavy}#1}\par\smallskip
}{%
  \smallskip\end{minipage}\end{lrbox}%
  {\setlength{\fboxsep}{5pt}\setlength{\fboxrule}{1pt}%
   \fcolorbox{appendixnavy}{appendixnavy!3}{\usebox{\promptboxcontent}}}\par\medskip
}
\newenvironment{finding}[1]{%
  \begin{tcolorbox}[
    colback=rulebg!55,
    colframe=rulecol,
    boxrule=0pt,
    leftrule=1.8pt,
    sharp corners,
    boxsep=0pt,
    left=5.5pt, right=4.5pt, top=3.5pt, bottom=3.5pt,
    before skip=4.5pt, after skip=4.5pt
  ]\textbf{#1.}\enspace
}{\end{tcolorbox}}
\makeatletter
\newcommand{\appendixentry}[2]{%
  \@dottedtocline{#1}{\ifnum#1=1 0em\else 1.1em\fi}{2.2em}%
  {\hyperref[#2]{\numberline{\ref*{#2}}\nameref*{#2}}}{\pageref{#2}}}
\makeatother

\title{How Questions Shape the Formation and Use of Inferences\\ in Large Language Models}
\author{
\textbf{Yifei Wang\textsuperscript{1}}\Thanks{Work partially done at SLB and Télécom Paris.}\hspace{3.5pt},
\textbf{Benedictus Kent Rachmat\textsuperscript{2,3}},
\textbf{Sky Chenwei Wan\textsuperscript{2,4}}\Thanks{Corresponding authors.}\hspace{3.5pt},\\
\textbf{Nils Holzenberger\textsuperscript{4}},
\textbf{Fabian M. Suchanek\textsuperscript{4}},
\textbf{Tianjun Hou\textsuperscript{2}},
\textbf{Zheng Zhang\textsuperscript{2}}\footnotemark[2]\\
\textsuperscript{1}Sorbonne Université, France \quad
\textsuperscript{2}AI Lab, SLB, France\\
\textsuperscript{3}LISN, CNRS, Université Paris-Saclay, France\\
\textsuperscript{4}LTCI, Télécom Paris, Institut Polytechnique de Paris, France\\
\texttt{\href{mailto:wang@ircam.fr}{wang@ircam.fr}} \quad
\texttt{\href{mailto:cwan5@slb.com}{cwan5@slb.com}} \quad
\texttt{\href{mailto:zzhang54@slb.com}{zzhang54@slb.com}}
}
\begin{document}
\raggedbottom
\setlength{\textfloatsep}{12pt plus 2pt minus 2pt}
\setlength{\dbltextfloatsep}{12pt plus 2pt minus 2pt}
\setlength{\abovecaptionskip}{6pt}
\maketitle

\begin{abstract}
What is the role of goals when large language models (LLMs) reason
from text?
In human reading comprehension, goals can either trigger an inference or shape the answer.
To explore this in LLMs, we use rule-application tasks where a question
specifies the goal.
Here, the premises can support more than one inference, 
while the question asks about only one of them.
We formulate hypotheses about where the goal enters the reasoning process and
apply causal interventions to hidden states to find the intermediate
representations supporting each hypothesis.
Across four open-weight LLMs, we find evidence that inference
formation is driven by the premises and largely independent of the
question, regardless of where it appears or what it asks about.
The question acts downstream instead, where our interventions
indicate that models first select the relevant inference and then
express it as an answer.
Goal dependence therefore varies across stages of reasoning, 
meaning LLMs can infer more than the answer requires. 
Our findings suggest that spontaneous inference and goal-directed reasoning coexist 
by operating sequentially, from premise-driven formation to goal-driven use.
\end{abstract}

\section{Introduction}
\label{sec:intro}

Suppose a statute says, \emph{``Canadian citizens qualify for a
grant, and anyone working in Canada qualifies for a housing
stipend.''} L\'ea is a Canadian citizen working in Canada. You may
have already inferred that she qualifies for both, even though no
question appears in the text asking whether she qualifies or which
benefit matters.

This example illustrates a classic question in cognitive science
and reading research. \emph{What is the role of goals in reading
comprehension?} Readers routinely draw inferences that a text leaves
unstated, while goals guide both how they process a text and how
they answer from it. Research distinguishes \emph{automatic}
inferences, formed without a specific goal, from \emph{strategic}
ones guided by a reader's purpose \citep{mckoon1992inference}, and
shows that changing the goal shifts which inferences form from the
same text \citep{vandenbroek2001goals}. In human reading comprehension,
spontaneous inference and goal-directed processing coexist rather
than exclude each other \citep{vandenbroek2015inference}. Large
language models (LLMs) face an analogous situation whenever they
read premises in context and answer questions about what follows.
How, then, does goal dependence operate in LLMs?

An explicit goal, such as a question or an instruction,
can either trigger an inference or determine how an existing inference is used. 
Mechanistic studies show that LLMs
sometimes combine facts in anticipation of a question
\citep{han2026proactive} and sometimes do so only once the
question identifies a target \citep{tang2026entity}. LLMs can
also retain the same internal representation across instructions that
call for different answers
\citep{waldis2026instructions,sarkar2026contextual}. Together,
these findings show that a goal can play either role, leading
us to ask \textbf{how goal dependence is distributed across the
formation and use of the same inference}.

\begin{figure*}[t]
\centering
\includegraphics[width=\textwidth]{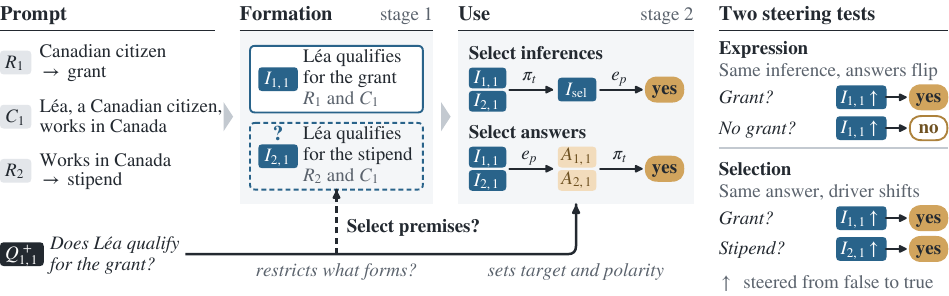}%
\caption{Where a question can act, on L\'ea's statute. Premises
($R_1, R_2, C_1$) support instantiated rules $I_{1,1}$ (grant) and
$I_{2,1}$ (stipend). Interventions test whether the question
$Q_{1,1}^+$ restricts formation (dashed arrow) or governs selection
and expression downstream (solid arrow), separating expression
(same $I_{1,1}\uparrow$, opposite answers) from selection (same
\emph{yes}, driver shifts $I_{1,1} \to I_{2,1}$). In every figure,
blue marks inferences and ochre answers.}
\label{fig:overview}
\end{figure*}

We investigate this question through \emph{rule application}. Here,
rules and cases supply enough information to form inferences
called \emph{instantiated rules}, while a separate question
specifies which inference matters and how its truth maps to the
answer. Functionally, solving the task involves \emph{forming}
instantiated rules from rules and cases, \emph{selecting} the
requested target, and \emph{expressing} the result as \emph{yes} or
\emph{no} (Figure~\ref{fig:overview}). We establish three
hypotheses (\emph{Select premises}, \emph{Select inferences}, and
\emph{Select answers}) by building a formalism for the components
and operations above (Section~\ref{sec:method}).
Each hypothesis implies a different set of intermediate representations.
Based on causal abstraction \citep{geiger2021abstractions}, 
we design a purely causal intervention framework on hidden states to test 
which of these representations play a causal role inside the LLM (Section~\ref{sec:datasets}).

Across four open-weight LLMs, our findings support \emph{Select
inferences} instead of \emph{Select premises} or \emph{Select
answers}.
\begin{itemize}
\setlength{\itemsep}{2pt}\setlength{\topsep}{3pt}\setlength{\parsep}{0pt}
\item \textbf{Premise-driven formation.} Contrary to \emph{Select
premises}, instantiated rules form from the premises regardless
of whether the question comes last, comes first, or asks about
another target (Sections~\ref{sec:tests} and~\ref{sec:unrequested}).
\item \textbf{Question-guided selection.} The question determines
which formed inference drives the answer, though competing inferences
interfere more when they share a premise span
(Section~\ref{sec:selection}).
\item \textbf{Selection before expression.} Interventions in later
layers suggest that models select an instantiated rule before
expressing it as \emph{yes} or \emph{no}, rather than choosing among
candidate answers as \emph{Select answers} predicts
(Section~\ref{sec:path}).
\end{itemize}

Returning to our opening question, LLMs do not choose between
spontaneous inference and goal-directed reasoning. Instead, they can exist simultaneously. 
LLMs separate the two across the forward pass, letting inferences form
from the premises before using the question to select and express
them. We further argue that the causal role of 
an intermediate representation varies with the goal and the stage of computation. 
Understanding how goals guide reasoning 
therefore requires tracing this role across both dimensions.\iftaclpubformat\footnote{We will publicly release our code and datasets upon publication.}\else\footnote{We will publicly release our code and datasets upon publication.}\fi{}

\section{Rule Application and Causal Hypotheses}
\label{sec:method}
\label{sec:task}

\subsection{Task decomposition and formalization}
\label{sec:functional-decomp}

A rule-application problem comprises rules (stating how facts lead
to a conclusion), cases (supplying the facts), a question
specifying which target rule--case pair to evaluate and how to
express the outcome, and an answer
\citep{clark2020ruletaker,tafjord2021proofwriter,picco2021neuralunification}:
\begin{equation*}
\begin{aligned}
\text{Rules:} &\quad \{R_i\}_{i=1}^{n_R},\\
\text{Cases:} &\quad \{C_j\}_{j=1}^{n_C},\\
\text{Question:} &\quad Q_t^p,\\
\text{Answer:} &\quad A.
\end{aligned}
\end{equation*}
Here $t = (i, j)$ indexes the requested pair $(R_i, C_j)$,
and $p$ specifies the required answer form.

Following cognitive accounts of reasoning and question
answering \citep{johnsonlaird1983mental,graesser1990quest},
we decompose the mapping from these inputs to $A$ into three operations.
\emph{Formation} ($f$) integrates the information needed from a rule
and a case to produce an \emph{instantiated rule}. \emph{Selection}
($\pi_t$) picks out the entry corresponding to the target $t$.
\emph{Expression} ($e_p$) turns an instantiated rule into an answer
in the form $p$. Formally,
\begin{equation}
\begin{aligned}
 f(R_i, C_j) &= I_{i,j},\\
 \pi_t\bigl(\{X_{i,j}\}\bigr) &= X_t,\\
 e_p(I_{i,j}) &= A_{i,j},
\end{aligned}
\label{eq:application}
\end{equation}
where $I_{i,j}$ is the instantiated rule for $(R_i, C_j)$,
$A_{i,j}$ is its candidate answer under $p$, and $X_{i,j}$ is
$(R_i, C_j)$, $I_{i,j}$, or $A_{i,j}$ ($f$ and $e_p$ apply
elementwise).

\subsection{Goal dependence and causal hypotheses}
\label{sec:representations}
\label{sec:hypothesis}
\label{sec:use-hypotheses}

In this decomposition, the question $Q_t^p$ supplies the
explicit goal through two parameters. The target $t$ governs
selection and the required form $p$ governs expression,
whereas formation depends only on a rule and a case. Locating where the question takes effect comes down to ordering
selection ($\pi_t$) relative to formation ($f$) and expression
($e_p$). Because expression must follow formation, only three pathways are possible (Table~\ref{tab:hypotheses}).
Under \emph{Select premises}, the
target $t$ narrows formation to the requested pair so that only
$I_{\mathrm{sel}}$ is formed. Under \emph{Select inferences} and
\emph{Select answers}, formation produces $\{I_{i,j}\}$
independently of $Q_t^p$, leaving selection to act downstream either
before or after expression.

We separate different hypotheses via causal abstraction
\citep{geiger2021abstractions}, testing whether an internal
representation matches the causal role of an intermediate variable
in Table~\ref{tab:hypotheses}. Intervening on a candidate
representation should therefore mirror that variable's position in
the pathway.

\begin{table}[t]
\centering\tablefont
\setlength{\tabcolsep}{0.42pt}
\begin{tabular}{@{}l@{\hspace{4pt}}ccccccc@{}}
\toprule
Account & \multicolumn{7}{@{}l@{}}{Pathway}\\
\midrule
Select premises & $\{R_i\},\!\{C_j\}$ & $\xrightarrow{\pi_t}$ & $(R, C)_t$ & $\xrightarrow{f}$ & $I_{\mathrm{sel}}$ & $\xrightarrow{e_p}$ & $A$\\
\addlinespace[2pt]
Select inferences & $\{R_i\},\!\{C_j\}$ & $\xrightarrow{f}$ & $\{I_{i,j}\}$ & $\xrightarrow{\pi_t}$ & $I_{\mathrm{sel}}$ & $\xrightarrow{e_p}$ & $A$\\
\addlinespace[2pt]
Select answers & $\{R_i\},\!\{C_j\}$ & $\xrightarrow{f}$ & $\{I_{i,j}\}$ & $\xrightarrow{e_p}$ & $\{A_{i,j}\}$ & $\xrightarrow{\pi_t}$ & $A$\\
\bottomrule
\end{tabular}
\caption{Three causal pathways ordered by where selection ($\pi_t$)
acts relative to formation ($f$) and expression ($e_p$), with
$I_{\mathrm{sel}} = I_t$ for the requested target $t$.}
\label{tab:hypotheses}
\end{table}

\section{Experimental Setup}
\label{sec:datasets}

\subsection{Data preparation}
\label{sec:data}

\paragraph{Instantiation and layouts.}
Each rule defines two mutually exclusive outcomes
($\llbracket I\rrbracket = 1$ when its condition holds and $0$
otherwise). The question requests \yes{} (coded as $1$) or \no{}
(coded as $0$) with polarity $p \in \{+, -\}$, asking either the
\emph{direct question} $\Qp$ (outcome~1) or the \emph{complementary
question} $\Qm$ (outcome~2):
\begin{gather*}
\llbracket I\rrbracket \in \{0, 1\},\quad A \in \{\yes{}, \no{}\},\quad p \in \{+, -\},\\
e_+(I) = \llbracket I\rrbracket,\quad e_-(I) = 1 - \llbracket I\rrbracket.
\end{gather*}
Every prompt follows one template with a fixed answer
suffix, listing additional rules or cases in the same format when
multiple targets are present (shown with $Q$ last):
\begin{quote}\begin{minipage}{\linewidth}\footnotesize\raggedright
Rule: If $\langle$\textit{condition}$\rangle$, the case is
$\langle$\textit{outcome~1}$\rangle$. Otherwise it is
$\langle$\textit{outcome~2}$\rangle$.\\
Case: $\langle$\textit{facts}$\rangle$\\
Question: Is the case $\langle$\textit{outcome~1}$\rangle$ ($\Qp$) /
$\langle$\textit{outcome~2}$\rangle$ ($\Qm$)?\\
Answer with yes or no.\enspace Answer:
\end{minipage}\end{quote}
Reordering rules, cases, and $Q$ while keeping ``Answer:'' last
controls whether causal masking hides $Q$ or
exposes it while the LLM reads the premises
(Table~\ref{tab:layouts}). For brevity, we drop target indices in
$(1, 1)$ ($I, Q^\pm$) and write $t \in \{1, 2\}$ ($I_t, A_t, Q_t^\pm$)
for the two targets in $(2, 1)$ and $(1, 2)$.

\begin{table}[t]
\centering\tablefont
\setlength{\tabcolsep}{1.5pt}
\begin{tabular*}{\columnwidth}{@{\extracolsep{\fill}}llll@{}}
\toprule
$(n_R, n_C)$ & Premise order & $Q$ position & Questions\\
\midrule
$(1, 1)$ & RC, CR & last, mid., first (6) & $\Qp, \Qm$\\
\addlinespace[2pt]
$(2, 1)$ & $R_1R_2C$, $CR_1R_2$ & last, first (8) & $Q_1^\pm, Q_2^\pm$\\
\addlinespace[2pt]
$(1, 2)$ & $C_1C_2R$, $RC_1C_2$ & last, first (8) & $Q_1^\pm, Q_2^\pm$\\
\bottomrule
\end{tabular*}%
\caption{Settings and block layouts instantiating
Section~\ref{sec:method}, with layout counts in parentheses. For
$(1, 1)$, orders follow block sequence (RCQ, CRQ, RQC, CQR, QRC,
QCR). For $(2, 1)$ and $(1, 2)$, shared-premise position, mention
order, and $Q$ position give $2 \times 2 \times 2 = 8$ layouts
crossed with all four truth combinations.}
\label{tab:layouts}
\end{table}

\paragraph{Adapted tasks.}
We construct ten rule-application tasks by adapting
selected domain rules from KITE \citep{wan2026grammar}, SARA
\citep{holzenberger2020sara}, and Internal Revenue Code
Section~102(a), alongside one synthetic policy-eligibility task
(Table~\ref{tab:tasks}, task specifications and sizes in
Appendices~\ref{apx:tasks} and~\ref{apx:two-target-data}, sample
prompts in Appendix~\ref{apx:samples}).

\begin{table}[t]
\centering\tablefont
\setlength{\tabcolsep}{1.25pt}
\begin{tabular*}{\columnwidth}{@{\extracolsep{\fill}}lll@{}}
\toprule
Task & $(n_R, n_C)$ & Condition for outcome~1\\
\midrule
Fog & $(1,1), (2,1)$ & 5-hour min visibility $\le \theta$\\
Blizzard & $(1,1), (2,1)$ & 5-hour max wind speed $\ge \theta$\\
Frost & $(1,1), (2,1)$ & 5-hour min dew point $\le \theta$\\
PressureTest & $(1,1)$ & Volume or pressure fits $u$\\
\midrule
Country & $(1,1)$ & Work or citizenship in $u$\\
Age & $(1,1)$ & Either spouse aged $\ge\theta$\\
Relatives & $(1,1)$ & Employer is 1 of 3 relatives\\
Receipts & $(1,1)$ & Receipt of type $u$\\
Statutory income & $(2,1)$ & Income $>\theta$ (statute)\\
\midrule
Policy eligibility & $(2,1), (1,2)$ & Income $>\theta$ (plan)\\
\bottomrule
\end{tabular*}%
\caption{The ten rule-application tasks grouped by source (KITE,
SARA and IRC Section~102(a), synthetic), with single-target prompt
examples in Table~\ref{tab:apx-wording}. Each rule varies $\theta$,
$u$, or a list across both truth values of $I$.}
\label{tab:tasks}
\end{table}

\paragraph{Counterfactual pairs and splits.}
\label{sec:pairs}
A \emph{pair} $(x, x')$ consists of two prompts from
one task differing in a single premise block. A \emph{flip} pair
reverses $\llbracket I\rrbracket$ for one target while keeping any
other target fixed, giving a \emph{false end}
($\llbracket I\rrbracket = 0$) and a \emph{true end}
($\llbracket I\rrbracket = 1$), whereas a \emph{keep} pair preserves
$\llbracket I\rrbracket$. Writing $x = (R, C, Q)$, the rule- and case-flip sets are
$\mathcal{F}_R = \{(x, x') : x' = (R', C, Q)\}$ and
$\mathcal{F}_C = \{(x, x') : x' = (R, C', Q)\}$, with keep sets
$\mathcal{K}_R, \mathcal{K}_C$ defined analogously for keep edits
$R'', C''$. In multi-target prompts, each edit changes one
$R_i \to R_i'$ or $C_j \to C_j'$ while holding all other blocks
fixed. We split each task by
\emph{source unit} (such as a weather window, country pair, or
numerical family) into disjoint \emph{training} and
\emph{evaluation} partitions before pairing so layers and directions
chosen on training pairs are tested on unseen pairs
(Appendix~\ref{apx:pairs}).

\subsection{Models}
\label{sec:models}

We select four open-weight LLMs based on their capacity to solve our
tasks. We evaluate Qwen3.5 27B, Gemma 4 31B, Mistral Small 3.2 24B
Instruct, and Seed-OSS 36B Instruct\footnote{\raggedright Hugging
Face checkpoints \nolinkurl{Qwen/Qwen3.5-27B},
\nolinkurl{google/gemma-4-31B-it},
\nolinkurl{mistralai/Mistral-Small-3.2-24B-Instruct-2506}, and
\nolinkurl{ByteDance-Seed/Seed-OSS-36B-Instruct}.}, running all four
with their chat templates in one forward pass without written
reasoning (Appendix~\ref{apx:models}).

\subsection{Causal interventions}
\label{sec:interventions}
\label{sec:language}

\begin{table}[t]
\centering\tablefont
\setlength{\tabcolsep}{4pt}
\renewcommand{\arraystretch}{0.88}\setlength{\extrarowheight}{1.2pt}
\begin{tabular}{@{}w{l}{38pt}!{\hspace{3pt}}w{c}{34.17pt}!{\hspace{0.7pt}}w{c}{34.17pt}!{\hspace{4pt}}w{c}{34.17pt}!{\hspace{0.7pt}}w{c}{34.17pt}}
\toprule
& \multicolumn{2}{c}{Ask about this target} & \multicolumn{2}{c}{Ask about the other}\\
\cmidrule(r{4pt}){2-3}\cmidrule{4-5}
Variable & $Q_{i,j}^+$ & $Q_{i,j}^-$ & $Q_{i',j'}^+$ & $Q_{i',j'}^-$\\
\midrule
$I_{i,j}$ & $+$ & $-$ & $0$ & $0$\\
\addlinespace[0.7pt]
$I_{\mathrm{sel}}$ & $+$ & $-$ & $+$ & $-$\\
\addlinespace[0.7pt]
$A_{i,j}$ & $+$ & $+$ & $0$ & $0$\\
\midrule
$A$ & $+$ & $+$ & $+$ & $+$\\
\bottomrule
\end{tabular}%
\caption{Predicted answer shifts when one variable switches from
false to true (for $I$) or \no{} to \yes{} (for $A$, bottom
reference). $+$ shifts toward \yes{}, $-$ toward \no{}, and $0$ has
no effect.}
\label{tab:predictions}
\end{table}

\paragraph{Counterfactual predictions.}
Table~\ref{tab:predictions} gives the counterfactual shifts
\citep{geiger2021abstractions} for each variable of
Section~\ref{sec:hypothesis}. Selection sets which target columns
respond, expression sets whether the sign flips between $\Qp$ and
$\Qm$, and $I_{\mathrm{sel}}$ responds in every column because it
tracks whichever target $Q$ requests.

\paragraph{Units and directions.}
Each intervention targets one \emph{unit} $h_{\ell,s}(x)$, the
hidden states entering layer $\ell$, concatenated across the tokens
of span $s$ (Appendix~\ref{apx:scan}). A flip difference
$\Delta h_{\ell,s} = h_{\ell,s}(x') - h_{\ell,s}(x)$ mixes the
change in $\llbracket I\rrbracket$ with text-level variation that
also occurs when $\llbracket I\rrbracket$ stays fixed. We orient
flip differences from false to true, average them by edit, and
project out the \emph{keep-pair subspace} $U$ (at most five axes),
\begin{equation}
\begin{aligned}
 v_R&=(\mathrm{Id}-P_U)\,\mathbb{E}_{\mathcal{F}_R}\bigl[\Delta h_{\ell,s}\bigr],\\
 v_C&=(\mathrm{Id}-P_U)\,\mathbb{E}_{\mathcal{F}_C}\bigl[\Delta h_{\ell,s}\bigr],
\end{aligned}
\label{eq:directions}
\end{equation}
where $P_U$ projects onto the leading right singular vectors of
keep differences across both edits (Appendix~\ref{apx:directions}).
Fitting $v_R$ on rule flips and $v_C$ on case flips independently
lets us test whether both edits move hidden states along a common
direction. For ablation, $D_{16}$ collects
the 16 leading right singular vectors of normalized training flip
differences from both edits and leaves $U$ in place.

\paragraph{Intervention operators.}
Span interchange \citep{vig2020causal} substitutes the partner's
hidden states on the unit, steering \citep{turner2023steering} adds
$\alpha v$ at the false end and subtracts it at the true end, and
ablation, adapted from \citet{arditi2024refusal}, sets coordinates in
a subspace $D$ to their class-balanced training mean. Formally, each
intervention $\psi$ replaces $h_{\ell,s}$ by
$\psi(h_{\ell,s}) = h_{\ell,s} + \delta$,
\begin{equation}
 \delta=\left\{\begin{array}{@{\,}l@{\enspace}l@{}}
 0 & \text{\footnotesize none ($\psi_0$)}\\[2pt]
 \Delta h_{\ell,s} & \text{\footnotesize span interchange ($\psi_{\mathrm{int}}$)}\\[2pt]
 \alpha v & \text{\footnotesize steering ($\psi_{\mathrm{steer}}$)}\\[2pt]
 -P_D\bigl(h_{\ell,s}-\mathbb{E}[h_{\ell,s}]\bigr) & \text{\footnotesize ablation ($\psi_{\mathrm{abl}}$)}
 \end{array}\right.
\label{eq:operation}
\end{equation}

\paragraph{Measures.}
Let $A^\ast(x)$ be the correct answer to $x$. The LLM's answer
$A(x\mid\psi)$, read at the \emph{final token} (the last token of
the chat-formatted prompt), is \yes{} when the yes--no margin
$m(x\mid\psi) = \log\bigl[\Pr(\yes{}\mid x,\psi)/\Pr(\no{}\mid x,\psi)\bigr]$
is positive (Appendix~\ref{apx:models}). In scans, the
\emph{transfer rate} is the share of pairs where $x$ is answered
correctly without intervention ($B(x)=1$) and switches to
$A^\ast(x')$ under $\psi$,
\begin{equation}
 T(\psi;\mathcal F_R)=\mathbb E_{\mathcal F_R}\!
 \bigl[B(x)\mathbf{1}[A(x\mid\psi)=A^\ast(x')]\bigr],
 \label{eq:scan-rate}
\end{equation}
and identically for $\mathcal{F}_C$. For continuous preference,
$M(x\to x'\mid\psi)$ orients $m$ toward $A^\ast(x')$, and $\Delta M$ is
its change from $\psi_0$. The \emph{relative effect} is
\begin{equation}
 r(\psi;\mathcal{F}_R)=\frac{\mathbb{E}_{\mathcal{F}_R}\bigl[\Delta M(x\to x'\mid\psi)\bigr]}{\mathbb{E}_{\mathcal{F}_R}\bigl[\Delta M(x\to x'\mid\psi_{\mathrm{int}})\bigr]},
 \label{eq:relative}
\end{equation}
and analogously for $\mathcal{F}_C$, so $r = 0.5$ means a shift half
as large as that of span interchange. To test a direction $v$ across
questions without a partner prompt, steering a prompt $x_q$ asking
$q$ with $\psi_{\mathrm{steer}}(\pm\alpha v)$ gives the
\emph{symmetric steering shift}
\begin{equation}
 Z(v;q)=\tfrac12\bigl[m(x_q\!\mid\!{+}\alpha v)
                     -m(x_q\!\mid\!{-}\alpha v)\bigr],
 \label{eq:joint-response}
\end{equation}
whose sign ($+$ toward \yes{}, $-$ toward \no{}) matches
Table~\ref{tab:predictions}.
For ablation, the \emph{removed fraction} $\rho$ measures the share
of the false-to-true margin gap eliminated by $\psi_{\mathrm{abl}}$
(Appendix~\ref{apx:measures}).

\paragraph{Baselines and uncertainty.}
We steer at $|\alpha| \in \{0.5, 1, 2, 4\}$ ($|\alpha|=1$ matches
$\|v\|$) against equal-scale keep-pair and random directions, and
ablate against equal-rank keep and within-class subspaces orthogonal
to $D$, plus two random subspaces. We average within source units and
report 5th--95th percentile intervals from 2,000 bootstrap draws over
source units (Appendix~\ref{apx:directions}). An output is
\emph{flagged} as disrupted if an intervention cuts combined
\yes{}/\no{} probability below a quarter of its unperturbed value or
raises next-token entropy by more than $\log 2$.

\section{Goal Dependence in Rule Application}
\label{sec:results}
\label{sec:rici}

\begin{figure*}[t]
\centering
\includegraphics[width=\textwidth]{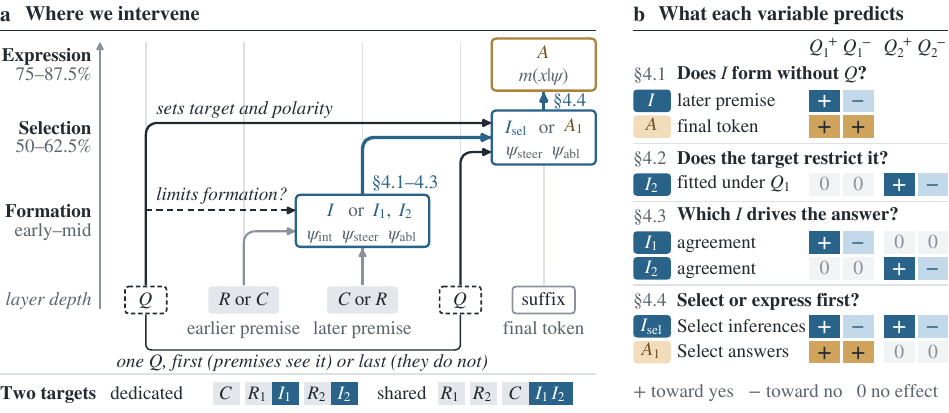}%
\caption{Map of the causal interventions in
Sections~\ref{sec:tests}--\ref{sec:path}. \textbf{a.} Regardless of
whether the single question $Q$ appears first or last, premises ($R$
and $C$) feed an early--mid formation unit $h_{\ell,s}$ on the later
premise, and $Q$ governs linear selection at 50\%--62.5\% depth
($I_{\mathrm{sel}}$ versus $A_1$, tested at the last content block,
template tokens, and final token) before \yes{}--\no{} expression at
75\%--87.5\% on shared Policy spans. Two targets fall on dedicated or
shared spans. \textbf{b.} Predicted shifts of $m(x\mid\psi)$ when a variable
turns true (Table~\ref{tab:predictions}).}
\label{fig:protocols}
\vspace{-4pt}
\end{figure*}

To trace how goal dependence is distributed across the pathways in
Table~\ref{tab:hypotheses}, our causal interventions
(Figure~\ref{fig:protocols}) address four research questions. We test
whether an instantiated rule forms independently of $Q$
(\textbf{RQ1}, Section~\ref{sec:tests}), whether $Q$'s target
restricts formation (\textbf{RQ2}, Section~\ref{sec:unrequested}),
whether $Q$ determines which inference drives the answer
(\textbf{RQ3}, Section~\ref{sec:selection}), and in what order
selection and expression occur (\textbf{RQ4}, Section~\ref{sec:path}).

\subsection{RQ1: Does an instantiated rule form independently of \texorpdfstring{$Q$}{Q}?}
\label{sec:tests}
\label{sec:res-flow}

\paragraph{Experimental design.}
In Age, suppose a taxpayer qualifies for an additional amount if
either spouse has reached age 67, and the case gives ages 59 and 73.
Raising the cutoff to 74 flips $\llbracket I\rrbracket$ from $1$ to
$0$ while the case text stays identical. Across all eight $(1, 1)$
tasks and all six orders (Table~\ref{tab:layouts}), let the
\emph{later premise} be whichever of $R$ and $C$ appears second, the
earliest span where both premises are visible under causal masking.
We scan spans and layers with $\psi_{\mathrm{int}}$ on up to 30
training pairs per edit (omitting edited rule tokens in rule-edit
scans) and select the earliest layer maximizing
$T_{\min} = \min\bigl(T(\psi_{\mathrm{int}};\mathcal{F}_R),\,
T(\psi_{\mathrm{int}};\mathcal{F}_C)\bigr)$
(Equation~\eqref{eq:scan-rate}). Any positive peak nominates a
\emph{candidate unit}. We contrast each later-premise unit against
the final token under $\Qp$ and $\Qm$, where
Table~\ref{tab:predictions} predicts polarity reversal $(+, -)$ for
$I$ versus same-answer $(+, +)$ for $A$
(Figure~\ref{fig:protocols}a,b).

\paragraph{Formation before $Q$ arrives.}
\label{sec:res-mediation}
Table~\ref{tab:orders} summarizes the scan, alignment, and ablation
results across all six prompt orders. With $Q$ last, span
interchange finds a later-premise candidate unit in most settings
across both premise orders. Case-first scans omit edited rule tokens
to prevent lexical transfer, which lowers $T_{\min}$ relative to
rule-first prompts. Because span interchange alone could still
reflect separate encodings of $R$ and $C$ stored side by side, we
next check whether rule and case edits move hidden states along a
shared direction. Across opposite evaluation halves
(Appendix~\ref{apx:directions}), $v_R$ and $v_C$ align strongly in
both $Q$-last orders (matching $v_C$'s median self-cosine of $0.44$
and $0.84$). To verify that the LLM actually relies on this
representation, we ablate $D_{16}$ with $\psi_{\mathrm{abl}}$ and
find that it removes over 60\% of the margin gap for both edits,
compared with 0.4\%--0.8\% for matched $Q$-last baselines (pooled
task breakdown in Table~\ref{tab:apx-units}).

\begin{figure}[t]
\centering
\includegraphics[width=\columnwidth]{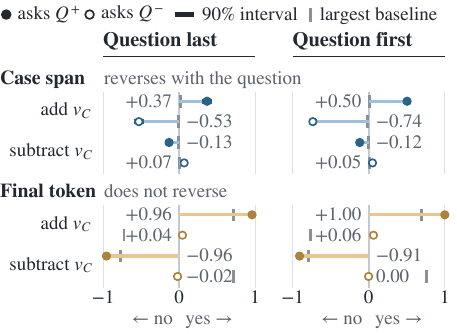}%
\caption{Steering along $v_C$ (fitted under $\Qp$) in Gemma on Age
(case layer 30, final layer 41), with 90\% intervals over 24 source
units and $r$ re-signed toward \yes{}. Dose 1 adds $v_C$ at false ends
or subtracts it at true ends. Grey ticks mark the largest baseline. At
the final token they are output-flagging random directions, whereas
keep-pair baselines stay below 0.11.}
\label{fig:age}
\end{figure}

\begin{figure*}[t]
\centering
\includegraphics[width=\textwidth]{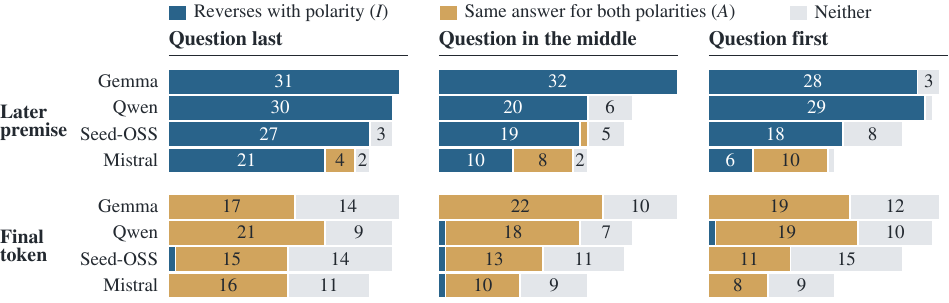}%
\caption{Later-premise and final-token shifts with question
polarity at dose 1, over settings with candidate units at both
spans (at most 32 per bar). Across $Q$ last, middle, and first, 93,
65, and 72 premise reversals exceed every baseline, and 102, 75, and
71 have all four 90\% intervals clear of zero.}
\label{fig:reversals}
\vspace{-4pt}
\end{figure*}

Erasing 16 dimensions could still remove separate encodings of $R$
and $C$, so we test sufficiency directly by steering rule-flip pairs
($\mathcal{F}_R$) along the single direction $v_C$ fitted on case
flips (Equation~\eqref{eq:relative}). Although the case text stays
identical, adding $v_C$ at false ends favors \yes{} under $\Qp$ and
\no{} under $\Qm$, with opposite shifts when subtracting $v_C$ at
true ends (Gemma on Age, Figure~\ref{fig:age}, left). Across all settings with positive
interchange, the median relative effect is $r = 0.37$ against
baselines at or below $0.05$. Calling a setting a \emph{reversal}
when mean shifts point toward the partner's correct answer across all
four question--end combinations, 109 of 118 $Q$-last settings reverse
on the later premise at dose 1 versus 1 at the final token
(Figure~\ref{fig:reversals}).

\begin{table}[t]
\centering\tablefont
\setlength{\tabcolsep}{4pt}
\renewcommand{\arraystretch}{0.88}\setlength{\extrarowheight}{1.2pt}
\begin{tabular}{@{}w{l}{20pt}!{\hspace{2pt}}*{5}{w{c}{23.59pt}!{\hspace{0.7pt}}}w{c}{23.59pt}}
\toprule
& & \multicolumn{2}{c}{Scan} & Align. & \multicolumn{2}{c}{Ablation}\\
\cmidrule(lr){3-4}\cmidrule(l){6-7}
Order & Acc. & Unit & $T_{\min}$ & $\gamma$ & $\rho_R$ & $\rho_C$\\
\midrule
RCQ & \cellcolor{heatI!80}91.1 & \cellcolor{heatI!95}97 & \cellcolor{heatI!90}0.90 & \cellcolor{heatI!45}0.46 & \cellcolor{heatI!65}0.63 & \cellcolor{heatI!70}0.70 \\
\addlinespace[0.7pt]
CRQ & \cellcolor{heatI!65}82.6 & \cellcolor{heatI!90}88 & \cellcolor{heatI!25}0.27 & \cellcolor{heatI!85}0.83 & \cellcolor{heatI!75}0.77 & \cellcolor{heatI!70}0.71 \\
\addlinespace[3pt]
RQC & \cellcolor{heatI!75}86.5 & \cellcolor{heatI!90}92 & \cellcolor{heatI!95}0.93 & \cellcolor{heatI!60}0.58 & \cellcolor{heatI!60}0.60 & \cellcolor{heatI!65}0.64 \\
\addlinespace[0.7pt]
CQR & \cellcolor{heatI!50}74.3 & \cellcolor{heatI!75}73 & \cellcolor{heatI!30}0.30 & \cellcolor{heatI!85}0.85 & \cellcolor{heatI!85}0.83 & \cellcolor{heatI!75}0.75 \\
\addlinespace[3pt]
QRC & \cellcolor{heatI!70}84.1 & \cellcolor{heatI!90}91 & \cellcolor{heatI!90}0.90 & \cellcolor{heatI!50}0.51 & \cellcolor{heatI!65}0.64 & \cellcolor{heatI!65}0.65 \\
\addlinespace[0.7pt]
QCR & \cellcolor{heatI!50}75.0 & \cellcolor{heatI!75}77 & \cellcolor{heatI!25}0.23 & \cellcolor{heatI!85}0.84 & \cellcolor{heatI!70}0.71 & \cellcolor{heatI!65}0.67 \\
\bottomrule

\end{tabular}%
\caption{Single-target results by prompt order, aggregated across all
four LLMs, eight tasks, and two polarities (64 settings per order).
Acc.\ is mean balanced accuracy (\%, chance 50). Unit is the share
(\%) of settings with a later-premise candidate unit. Over those
settings, the remaining columns show medians of scan transfer
($T_{\min}$), direction alignment ($\gamma$), and $D_{16}$ ablation
fractions ($\rho_R, \rho_C$, over settings with positive unperturbed
separation for both edits, Section~\ref{sec:tests}). Shading
deepens from chance for Acc.\ and from 0 elsewhere.}
\label{tab:orders}
\end{table}

\paragraph{Separation when $Q$ appears earlier.}
\label{sec:res-reading}
Repeating the same tests when $Q$ appears first barely alters
premise formation (Table~\ref{tab:orders}), and the later-premise
representation still behaves as $I$ rather than $A$. In Gemma on Age
under QRC, steering along $v_C$ on the case span still reverses
cleanly between $\Qp$ and $\Qm$, whereas the final-token direction
shifts toward the same answer under both polarities
(Figure~\ref{fig:age}, right). Across $Q$-first settings with
candidate units at both spans, 81 of 104 reverse on the later premise
at dose 1 versus 1 at the final token. The same contrast holds with
$Q$ in the middle, across doses $0.5$ to $4$, on unflagged outputs,
and on tasks whose $\Qm$ contains no explicit negation
(Figure~\ref{fig:reversals}, Tables~\ref{tab:apx-wording},
\ref{tab:apx-reversal}, and~\ref{tab:apx-doses}).

By contrast, final-token transfer remains at its maximum through the
deepest scanned layer in 96\% of settings and produces a
\emph{same-answer shift} (pushing
toward the same \yes{} or \no{} answer under both $\Qp$ and $\Qm$) in
over half of $Q$-first settings. All 10 $Q$-first exceptions where
later-premise steering produces a same-answer shift occur in Mistral,
with $\Qm$ balanced accuracy at most 46.3\%
(Figure~\ref{fig:reversals}, aggregate accuracy trend in
Figure~\ref{fig:apx-accuracy}). Because the same pattern appears
with $Q$ last when premises cannot attend to $Q$, these failures
arise during downstream expression rather than premise formation.

\begin{finding}{Finding 1}
LLMs form the instantiated rule $I$ on the premises regardless of
where the question appears, whether before, between, or after them.
\end{finding}

However, single-target prompts leave a stronger test of goal dependence
open. Even a question about ineligibility still requires assessing
eligibility. What happens when an upfront question makes a second
inference entirely unnecessary?

\subsection{RQ2: Does the question's target restrict formation?}
\label{sec:unrequested}

\begin{figure*}[t]
\centering
\includegraphics[width=\textwidth]{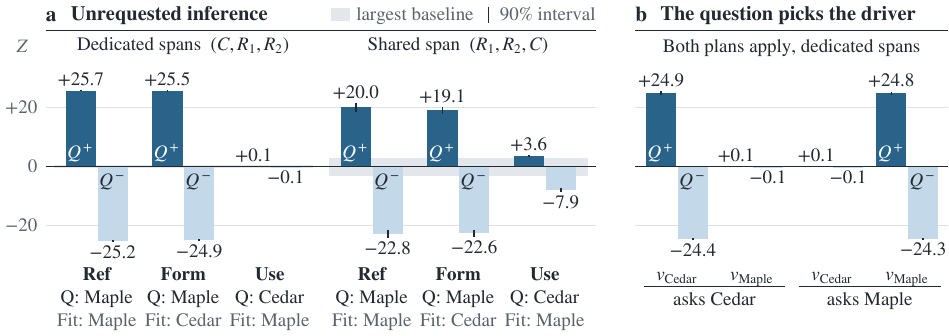}%
\caption{Gemma on Policy eligibility $(2, 1)$ ($Q$ first, dose 1,
all LLMs in Table~\ref{tab:apx-two-steering}). \textbf{a.} A Maple
direction fitted under Maple (\emph{Ref}) or Cedar
(\emph{Form}) reverses polarity on both spans, while Cedar
testing (\emph{Use}) stays near zero on dedicated spans. \textbf{b.}
Switching $Q$ flips which direction drives the same answer.}
\label{fig:two-target}
\vspace{-4pt}
\end{figure*}

\paragraph{Experimental design.}
In Policy eligibility $(2, 1)$, suppose an upfront question asks
whether Alice qualifies for Plan Cedar ($t = 1$), followed by the
cutoffs for Cedar and Maple ($t = 2$) and her income. Testing
whether the LLM still evaluates Maple (testing \emph{Select
premises} in Table~\ref{tab:hypotheses}) poses a dilemma, as asking about Maple
could trigger the inference while checking only Cedar's answer hides
it. We resolve this dilemma with $Q$ first by decoupling the fitting
question from the testing question (Figure~\ref{fig:protocols}a,b).
Let $v_2^{(q)}$ denote the target-2 direction fitted via
Equation~\eqref{eq:directions} on local flips $\mathcal{F}_{R_2}$
(or $\mathcal{F}_{C_2}$) while prompts ask $q$. Evaluating
$Z(v;q')$ (Equation~\eqref{eq:joint-response}) on unseen prompts
across fitting and testing questions defines three conditions,
\begin{equation*}
\begin{aligned}
\text{Ref}\enspace & v_2^{(Q_2^+)} \!\to\! Q_2^\pm,\\
\text{Form}\enspace & v_2^{(Q_1^+)} \!\to\! Q_2^\pm,\qquad
\text{Use}\enspace v_2^{(Q_2^+)} \!\to\! Q_1^\pm,
\end{aligned}
\end{equation*}
where \emph{Form} tests whether $v_2^{(Q_1^+)}$ reverses polarity
under $Q_2^\pm$, compared against
\emph{Ref} at native and matched norms and against \emph{Use}
(Appendix~\ref{apx:two-target}). Under causal masking, placing the
shared premise last in $(R_1, R_2, C)$ and $(C_1, C_2, R)$ maps both
targets onto one \emph{shared premise span}, whereas placing it
first in $(C, R_1, R_2)$ and $(R, C_1, C_2)$ gives each target a
\emph{dedicated premise span} at one shared layer.
We repeat with targets exchanged
across Policy eligibility $(2, 1)$ and $(1, 2)$.

\paragraph{Unrequested formation across spans.}
Figure~\ref{fig:two-target}a illustrates Gemma on Policy $(2, 1)$
with $Q$ first, and Table~\ref{tab:apx-two-steering} reports all
four LLMs across both settings. Wherever an LLM handles $\Qm$
behaviorally (Gemma and Qwen throughout, and Seed-OSS outside its
two weak $\Qm$ settings), a Maple direction fitted under Cedar
reverses polarity cleanly under Maple's questions, whereas Mistral
fails $\Qm$ behaviorally across all conditions. On dedicated spans under direct testing questions ($Q_2^+$),
\emph{Form} reaches 94\%--100\% of \emph{Ref} across all four LLMs
(with matched-keep subtraction preserving 98\%--101\% of \emph{Ref}),
while \emph{Use} stays at 0\%--3\% of \emph{Ref} except in Mistral
$(2, 1)$ (17\%) and keep-pair baselines remain negligible. On shared spans under $Q_2^+$, \emph{Form} still reaches
65\%--95\% natively and 88\%--110\% after norm matching. Unlike on
dedicated spans, however, \emph{Use} leaks substantially on shared
spans while remaining smaller than \emph{Form} in every LLM under
direct questions. We examine how this leakage relates to shared-span
overlap in Section~\ref{sec:selection}.

\begin{finding}{Finding 2}
Even when an upfront question specifies which target matters, LLMs
still form the inference for the unrequested target on both dedicated
and shared spans. This goes against \emph{Select premises}
(Table~\ref{tab:hypotheses}).
\end{finding}

\subsection{RQ3: Does the question determine which inference drives the answer?}
\label{sec:selection}

\begin{table*}[t]
\centering\tablefont
\setlength{\tabcolsep}{2pt}
\renewcommand{\arraystretch}{0.88}\setlength{\extrarowheight}{1.2pt}
\begin{tabular}{@{}w{l}{46pt}@{\hspace{4pt}}w{l}{38pt}!{\hspace{3pt}}*{2}{w{r}{22.75pt}!{\hspace{0.7pt}}w{r}{22.75pt}!{\hspace{3pt}}w{r}{22.75pt}!{\hspace{0.7pt}}w{r}{22.75pt}!{\hspace{8pt}}}w{r}{25.75pt}!{\hspace{0.7pt}}w{r}{25.75pt}!{\hspace{3pt}}w{r}{25.75pt}!{\hspace{0.7pt}}w{r}{25.75pt}!{\hspace{8pt}}@{\hspace{-8pt}}}
\toprule
& & \multicolumn{4}{c}{Agreement switch (Eq.~\ref{eq:switch})} & \multicolumn{4}{c}{Ablation $\rho$} & \multicolumn{4}{c}{Excess attenuation (Eq.~\ref{eq:atten})}\\
\cmidrule(r{8pt}){3-6}\cmidrule(r{8pt}){7-10}\cmidrule{11-14}
& & \multicolumn{2}{c}{Both true} & \multicolumn{2}{c}{Both false} & \multicolumn{2}{c}{Requested} & \multicolumn{2}{c}{Unrequested} & \multicolumn{2}{c}{$I_{\mathrm{sel}}$} & \multicolumn{2}{c}{$A_{i,j}$}\\
Setting & LLM & \multicolumn{1}{c}{Ded} & \multicolumn{1}{c}{Sh} & \multicolumn{1}{c}{Ded} & \multicolumn{1}{c}{Sh} & \multicolumn{1}{c}{Ded} & \multicolumn{1}{c}{Sh} & \multicolumn{1}{c}{Ded} & \multicolumn{1}{c}{Sh} & \multicolumn{1}{c}{Ded} & \multicolumn{1}{c}{Sh} & \multicolumn{1}{c}{Ded} & \multicolumn{1}{c}{Sh}\\
\midrule
Policy $(2,1)$ & Gemma & \cellcolor{heatI!100}24.5\,\pass & 0.3\,\fail & \cellcolor{heatI!100}18.0\,\pass & \cellcolor{heatI!100}3.1\,\pass & \cellcolor{heatI!80}0.80 & \cellcolor{heatI!70}0.71 & 0.00 & \cellcolor{heatI!50}0.50 & \cellcolor{heatI!35}$+$0.47 & \cellcolor{heatI!45}$+$0.77$^\dagger$ & \cellcolor{heatA!10}$+$0.03 & \cellcolor{heatA!10}$+$0.04$^\dagger$ \\
\addlinespace[0.7pt]
 & Mistral & \cellcolor{heatI!50}0.9\,\half & \cellcolor{heatI!50}0.03\,\half & \cellcolor{heatI!50}1.0\,\half & \cellcolor{heatI!50}0.1\,\half & \cellcolor{heatI!85}0.86 & \cellcolor{heatI!85}0.85 & \cellcolor{heatI!5}0.03 & \cellcolor{heatI!55}0.57 & \cellcolor{heatI!10}$+$0.05 & $-$0.02 & \cellcolor{heatA!10}$+$0.05 & \cellcolor{heatA!10}$+$0.06 \\
\addlinespace[0.7pt]
 & Qwen & \cellcolor{heatI!100}2.7\,\pass & \cellcolor{heatI!50}0.2\,\half & \cellcolor{heatI!100}2.6\,\pass & \cellcolor{heatI!100}0.2\,\pass & \cellcolor{heatI!75}0.75 & \cellcolor{heatI!60}0.60 & \cellcolor{heatI!5}0.04 & \cellcolor{heatI!35}0.36 & \cellcolor{heatI!40}$+$0.58 & \cellcolor{heatI!35}$+$0.49 & \cellcolor{heatA!10}$+$0.03 & \cellcolor{heatA!10}$+$0.04 \\
\addlinespace[0.7pt]
 & Seed-OSS & \cellcolor{heatI!100}5.7\,\pass & \cellcolor{heatI!50}0.02\,\half & \cellcolor{heatI!100}5.4\,\pass & \cellcolor{heatI!100}1.0\,\pass & \cellcolor{heatI!80}0.79 & \cellcolor{heatI!80}0.78 & 0.01 & \cellcolor{heatI!55}0.55 & \cellcolor{heatI!15}$+$0.09 & \cellcolor{heatI!100}$+$4.40 & \cellcolor{heatA!15}$+$0.10 & $-$0.02 \\
\addlinespace[3pt]
Policy $(1,2)$ & Gemma & \cellcolor{heatI!100}25.8\,\pass & \cellcolor{heatI!100}2.0\,\pass & \cellcolor{heatI!100}26.1\,\pass & \cellcolor{heatI!100}3.0\,\pass & \cellcolor{heatI!55}0.57 & \cellcolor{heatI!80}0.79 & 0.00 & \cellcolor{heatI!55}0.53 & \cellcolor{heatI!30}$+$0.34 & \cellcolor{heatI!55}$+$1.20$^\dagger$ & \cellcolor{heatA!10}$+$0.06 & \cellcolor{heatA!5}$+$0.01$^\dagger$ \\
\addlinespace[0.7pt]
 & Mistral & \cellcolor{heatI!50}1.1\,\half & \cellcolor{heatI!50}0.02\,\half & \cellcolor{heatI!50}1.5\,\half & \cellcolor{heatI!50}0.03\,\half & \cellcolor{heatI!90}0.90 & \cellcolor{heatI!85}0.84 & \cellcolor{heatI!5}0.05 & \cellcolor{heatI!45}0.47 & \cellcolor{heatI!15}$+$0.10 & \cellcolor{heatI!5}$+$0.01 & \cellcolor{heatA!10}$+$0.04 & \cellcolor{heatA!10}$+$0.03 \\
\addlinespace[0.7pt]
 & Qwen & \cellcolor{heatI!100}4.9\,\pass & \cellcolor{heatI!50}0.2\,\half & \cellcolor{heatI!100}5.0\,\pass & \cellcolor{heatI!100}0.1\,\pass & \cellcolor{heatI!55}0.54 & \cellcolor{heatI!60}0.59 & \cellcolor{heatI!5}0.03 & \cellcolor{heatI!40}0.41 & \cellcolor{heatI!35}$+$0.53 & \cellcolor{heatI!55}$+$1.14 & \cellcolor{heatA!10}$+$0.05 & \cellcolor{heatA!10}$+$0.02 \\
\addlinespace[0.7pt]
 & Seed-OSS & \cellcolor{heatI!100}11.0\,\pass & \cellcolor{heatI!50}0.1\,\half & \cellcolor{heatI!100}12.5\,\pass & \cellcolor{heatI!50}0.1\,\half & \cellcolor{heatI!80}0.79 & \cellcolor{heatI!70}0.72 & 0.00 & \cellcolor{heatI!60}0.60 & $-$0.38 & \cellcolor{heatI!85}$+$2.94 & \cellcolor{heatA!20}$+$0.17 & \cellcolor{heatA!15}$+$0.11 \\
\bottomrule

\end{tabular}%
\caption{Policy eligibility ($Q$ first, dose 1) on dedicated (Ded)
and shared (Sh) spans. Numerical switch entries average
Equation~\eqref{eq:switch} over polarities, while symbols count
polarities with a full target switch (\pass{} both, \half{} one,
\fail{} none). Attenuation is read at 62.5\% Template (Ded) and 50\%
Content (Sh, $^\dagger$62.5\% Template, Table~\ref{tab:apx-two-path}).
Shading deepens with full switches, $\rho$, and attenuation.}
\label{tab:two-target}
\vspace{-4pt}
\end{table*}

\paragraph{Experimental design.}
To test whether $Q$ controls which inference drives the answer, we
must separate target selection from changes in the output. When two
targets have opposite truth values, switching $Q$ changes the answer
itself. We therefore test causal selection on \emph{agreement}
prompts ($\llbracket I_1\rrbracket = \llbracket I_2\rrbracket$), such
as when Alice qualifies for both Cedar and Maple so that both the
premises and the answer (\yes{}) stay fixed while only the requested
target $t$ varies. Across Policy eligibility and the four $(2, 1)$
domain tasks with $Q$ first, we pair this causal test with an
interference check on \emph{disagreement} prompts. Writing
$Z_t(q) = Z(v_t;\,q)$ (Equation~\eqref{eq:joint-response}) for
local-flip directions $v_1 = v_1^{(Q_1^+)}$ and
$v_2 = v_2^{(Q_2^+)}$, let $d(q) = Z_1(q) - Z_2(q)$ and
$p \in \{+1, -1\}$. Switching from target 2 to target 1 should shift
relative causal influence toward target 1 at either polarity,
\begin{equation}
 \tfrac{p}{2}\bigl[d(Q_1^p)-d(Q_2^p)\bigr]>0.
 \label{eq:switch}
\end{equation}
We report this switch and full target switches ($p\,d(Q_1^p) > 0$ and
$p\,d(Q_2^p) < 0$), verify norm-matched and matched-keep baselines,
and test necessity via $\psi_{\mathrm{abl}}$ on each target's
$D_{16}$ ($\rho$ for requested versus unrequested targets,
Appendix~\ref{apx:two-target}). Second, on \emph{disagreement}
prompts ($\llbracket I_1\rrbracket \neq \llbracket I_2\rrbracket$),
we measure the accuracy gap relative to agreement prompts alongside
geometric overlap ($\cos(v_1, v_2)$ and $D_{16}$ overlap). Because
placing the shared premise last is rule-first in $(2, 1)$ but
case-first in $(1, 2)$, Table~\ref{tab:orders}'s rule-first
advantage predicts opposite signs across the two settings, whereas
shared-span interference predicts wider gaps in both.

\paragraph{Selective use and shared-span interference.}
Figure~\ref{fig:two-target}b and Table~\ref{tab:two-target} show the
$Q$-first selection results. Polarity-averaged agreement switching is
positive in 32/32 Policy and 30/30 dedicated domain comparisons,
versus 22/32 on shared domain spans. On Policy, on dedicated spans, Gemma,
Qwen, and Seed-OSS reverse the dominant driver at both polarities
(intact under norm-matched and matched-keep baselines), and ablating
the requested target removes 54\%--90\% of the margin gap versus
0\%--5\% for the unrequested target. On shared spans, switching drops to a weak bias that often lacks a
full switch, though ablating the requested target still exceeds the
unrequested one in every Policy setting (59\%--85\% vs.\ 36\%--60\%).

With $Q$ first, shared spans widen the agreement-minus-disagreement
gap across all six task settings (Table~\ref{tab:apx-two-behavior}),
reaching $+9.7$--$+19.6$ points on the four $(2, 1)$ domain tasks
versus $-2.4$ to $+2.8$ on dedicated spans. On Policy, the gap flips
sign with $Q$ last ($+5.6$ versus $-5.3$), consistent with a
rule-first advantage, but turns positive in both $(2, 1)$ and $(1, 2)$
with $Q$ first, consistent with shared-span interference. These gaps
align with higher $D_{16}$ overlap on shared than dedicated spans in
all six settings ($0.32$--$0.71$ vs.\ $0.18$--$0.25$, Policy cosine
$0.78$--$0.82$).

\begin{finding}{Finding 3}
The question controls which formed inference drives the answer. When
targets occupy separate spans, LLMs disregard the unrequested
inference cleanly. Even when both share a span, selective control
persists despite higher overlap and interference.
\end{finding}

\subsection{RQ4: In what order do selection and expression occur?}
\label{sec:path}

\paragraph{Experimental design.}
Premise interventions predict the same four-question pattern under
both \emph{Select inferences} and \emph{Select answers} in
Table~\ref{tab:hypotheses}. To separate them downstream, we extract
candidate directions at four depths (50\%--87.5\%) across the last
content block (last premise with $Q$ first, $Q$ with $Q$ last),
template tokens, and final token
(Figure~\ref{fig:protocols}a,b, Appendix~\ref{apx:two-target}).
Writing Policy eligibility $(1, 2)$ with Alice ($t = 1$) and Bob
($t = 2$), let $\mathcal{F}_1$ denote all local and shared flips that
change Alice's truth value alone, with flip difference $\Delta h(q)$
under $q$. We define candidate directions
\begin{equation}
\begin{aligned}
 v_{\mathrm{sel}}&=\mathbb{E}\bigl[(\llbracket I_1\rrbracket\!-\!\llbracket I_2\rrbracket)\bigl(h(Q_1^p)\!-\!h(Q_2^p)\bigr)\bigr],\\
 v_{A_1}&=\tfrac12\,\mathbb{E}_{\mathcal{F}_1}\bigl[\Delta h(Q_2^+)-\Delta h(Q_2^-)\bigr].
\end{aligned}
\label{eq:candidates}
\end{equation}
On disagreement prompts, switching $Q$ from Bob to Alice flips
$I_{\mathrm{sel}}$ at fixed premises, and averaging equally over $p$
and over which applicant qualifies cancels invariant additive $A$ and
target-wording components. Under \emph{Select answers}, a flip in
$\mathcal{F}_1$ flips $A_1$ while $Q_2^p$ holds Bob fixed, so
differencing $\Delta h$ across polarities cancels invariant additive
$I_1$ components to target $A_1$ (analogously for each $A_{i,j}$). We steer each direction alone with $\psi_{\mathrm{steer}}$
against Table~\ref{tab:predictions} ($(+, -, +, -)$ for
$I_{\mathrm{sel}}$ versus $(+, +, 0, 0)$ for $A_{i,j}$). To test
mediation, let
$Z_t^{\mathrm{rev}} = \tfrac12\bigl[Z_t(Q_t^+) - Z_t(Q_t^-)\bigr]$
be the symmetric polarity-reversing steering shift
(Equation~\eqref{eq:joint-response}) and
$Z_t^{\mathrm{rev}}\bigl(\psi_{\mathrm{abl}}(v)\bigr)$ the same shift
when downstream $\psi_{\mathrm{abl}}(v)$ removes $v$. We report
excess attenuation beyond a same-layer random direction
$v_{\mathrm{rand}}$,
\begin{equation}
\begin{aligned}
 \Delta Z(v) &= Z_t^{\mathrm{rev}} - Z_t^{\mathrm{rev}}\bigl(\psi_{\mathrm{abl}}(v)\bigr),\\
 \Delta Z_{\mathrm{ex}}(v) &= \Delta Z(v) - \Delta Z(v_{\mathrm{rand}}),
\end{aligned}
\label{eq:atten}
\end{equation}
with wording and \yes{}--\no{} baselines
(Table~\ref{tab:apx-two-path}).

\paragraph{Downstream mediation.}
Across 95 completed settings (six task settings $\times$ four LLMs
$\times$ four span-type $\times$ $Q$-position layouts, 1 failed scan),
requiring every predicted nonzero shift
at one position and depth in 50\%--62.5\% to clear zero and the
same-layer random baseline at 90\% (predicted zeros straddling zero),
$I_{\mathrm{sel}}$ matches $(+,-,+,-)$ in 65 settings (22/24 Qwen,
17/24 Gemma, 15/23 Seed-OSS, 11/24 Mistral), versus 1 of 95 for
$A_{i,j}$'s $(+,+,0,0)$ (at most 0.06 log-odds). This argues against
linear $A_{i,j}$, leaving nonlinear encodings open.

On shared Policy spans ($Q$ first), ablation shows a depth
progression in Qwen and Seed-OSS, measured as
$100\,\Delta Z_{\mathrm{ex}}(v)/Z_t^{\mathrm{rev}}$
(Tables~\ref{tab:two-target} and~\ref{tab:apx-two-path}). At 50\%
content depth, ablating $I_{\mathrm{sel}}$ removes 16\%--50\% of
upstream steering (under 2\% for \yes{}--\no{} or $A_{i,j}$). At
62.5\% template depth, $I_{\mathrm{sel}}$ overlaps with emerging
\yes{}--\no{} representations, and $A_{i,j}$ attenuates strongly
because steering it there shifts all four questions toward \yes{}
(the \yes{}--\no{} pattern) rather than $(+,+,0,0)$. By 87.5\% at the
final token, \yes{}--\no{} ablation removes 62\%--93\% in Mistral,
Qwen, and Seed-OSS (27\%--30\% Gemma).

\begin{finding}{Finding 4}
Across the linear directions we test, LLMs select the relevant
inference $I_{\mathrm{sel}}$ before mapping it to \yes{} or \no{}.
This supports \emph{Select inferences} over \emph{Select answers}.
\end{finding}

\section{Related Work}
\label{sec:related}

\begin{table}[t]
\centering\tablefont
\setlength{\tabcolsep}{2pt}
\renewcommand{\arraystretch}{0.86}
\begin{tabular}{>{\raggedright\arraybackslash}p{0.365\columnwidth}>{\raggedright\arraybackslash}p{0.18\columnwidth}>{\raggedright\arraybackslash}p{0.395\columnwidth}}
\toprule
Study & $Q$ supplies & Main finding\\
\midrule
List filtering \citep{sensharma2026filter} & Match criterion & End filtering, or flags with $Q$ first\\
\addlinespace[2pt]
Propositional logic \citep{chen2026proplogic} & Logic formula & Computation staged by depth\\
\addlinespace[2pt]
Entity tracking \citep{tang2026entity} & Queried box & Aggregation at the last token\\
\addlinespace[2pt]
Multi-rule deduction \citep{hong2025implies} & Queried prop. & Core circuit active mainly after $Q$\\
\addlinespace[2pt]
Relation chains \citep{han2026proactive} & Person, relation & Composition before $Q$ and at the last token\\
\midrule
\rowcolor{rulebg} This work & Polarity, target & $I$ forms on premises even unrequested, and $Q$ selects and maps downstream\\
\bottomrule
\end{tabular}%
\caption{What $Q$ supplies across mechanistic studies, alongside each study's main finding.}
\label{tab:question-supplies}
\vspace{-6pt}
\end{table}

\paragraph{When inferences form.}
Human reading research shows that inference is neither purely
automatic nor purely goal-driven
\citep{mckoon1992inference,graesser1994constructing,vandenbroek2015inference},
with spontaneous deductions before a question
\citep{lea1995online} alongside purpose-driven shifts
\citep{narvaez1999purpose,vandenbroek2001goals}. A similar split
appears in mechanistic studies of LLMs, which report both
query-free state tracking \citep{li2021implicit} and query-time
aggregation \citep{tang2026entity}. Part of this split reflects what
information $Q$ supplies (Table~\ref{tab:question-supplies}). When $Q$ supplies a match criterion, filtering can wait for $Q$
\citep{sensharma2026filter}, whereas a logic formula is processed in
the same depth stages under either prompt order
\citep{chen2026proplogic}. Even when premises
state all rules and facts, the main circuit can activate mainly after
$Q$ names the queried proposition \citep{hong2025implies}. Under sufficient premises,
\citet{han2026proactive} show that cues to an anticipated query
boost proactive composition. Varying $Q$ directly, we find that
LLMs form $I$ before $Q$ arrives and still encode whether an
unrequested rule holds with $Q$ first.

\paragraph{From internal inferences to answers.}
A second line of work separates internal task outcomes from output
mappings in multiple-choice answering
\citep{lieberum2023circuit,wiegreffe2025answer,wong2026bind} and
in-context learning \citep{tao2024inference}, consistent with
evidence that instruction flow matters far more at later positions
than on the evaluated input \citep{waldis2026instructions}. Closer to our setting, LLMs encode truth separately from statement
polarity \citep{burger2024truth} and required output
\citep{sarkar2026contextual}, and evaluate a rule separately from
answer wording on single-target affirmative prompts
\citep{wu2023boundless}. Unlike work on stated claims or final-token hidden states, we
isolate a premise-level inference before $Q$ and show that selection
precedes expression downstream.

\paragraph{Rule application as a test of goal dependence.}
Linking formation to answering requires varying the premises
independently of the question. Natural-language rule reasoning
provides this three-part structure of rules, facts, and questions
\citep{saeidi2018interpretation,clark2020ruletaker,tafjord2021proofwriter,picco2021neuralunification}.
Prior work has mainly tested how well language models follow complex
statutory, deontic, or contextual rules
\citep{holzenberger2020sara,sun2024rulebench,dou2026deonticbench,fu2026rules},
or studied the mechanisms of multi-step reasoning
\citep{hou2023mechanistic,brinkmann2024mechanistic,yang2024latent}.
Keeping deduction single-step lets us vary $Q$ and trace one
inference from formation to answering.

\section{Conclusion}
\label{sec:discussion}

Across our tasks, goal dependence concentrates in downstream use
rather than formation. LLMs form instantiated rules
whether the question appears before or after the premises, and still
encode whether an unrequested rule holds under an upfront question.
The question governs how those inferences become an answer, selecting
the requested inference before mapping it to \yes{} or \no{} across
our tested linear directions (\emph{Select inferences},
Table~\ref{tab:hypotheses}). Spontaneous
inference and goal-directed reasoning thus operate sequentially within
a single forward pass. The same inference forms first, then relies on the question for
selection and expression.

A secondary finding is that sharing a premise span increases
representational overlap and disagreement interference, whereas
separate spans avoid it. This suggests a practical consideration for organizing multi-rule
prompts. For causal interpretability, testing a representation under a
single question or at a single reasoning stage is not enough. Understanding how
goals guide reasoning requires tracing a representation's causal role
across both goals and stages of computation.

\section*{Limitations}

\paragraph{Tasks and reasoning scope.}
Short, explicit prompts may cue a question even with $Q$ last, and
longer or noisier texts may increase selectivity. Testing single-step rules in one pass, with numeric paired cutoffs,
leaves multi-hop, chain-of-thought, and categorical selection open.

\paragraph{Model scale and architecture.}
Our four dense 24B--36B LLMs already differ in $\Qm$ inversion,
leaving MoE models and other scales untested.

\paragraph{Interventions and measurement.}
Because we ablate one span and layer at a time, $\rho$ can
underestimate necessity under parallel routes. Our tests do not
settle whether the 16-dimensional ablation subspace matches the
steering direction, or whether $I$ encodes more than
$\llbracket I\rrbracket$. Whether removing shared-span overlap cuts
interference awaits future work.

\iftaclpubformat
\section*{Acknowledgements}

We thank the SLB AI Lab for hosting and supporting part of this work, and
Matthieu Labeau for help during Yifei's internship there. This project was provided with AI computing and storage
resources by GENCI at IDRIS thanks to the grant 2026-AD011016508R1.
\fi

\bibliographystyle{acl_natbib}
\bibliography{custom}

@inproceedings{wu2023boundless,
  title     = {Interpretability at Scale: Identifying Causal Mechanisms in {Alpaca}},
  author    = {Wu, Zhengxuan and Geiger, Atticus and Icard, Thomas and Potts, Christopher and Goodman, Noah D.},
  booktitle = {Advances in Neural Information Processing Systems (NeurIPS)},
  volume    = {36},
  pages     = {78205--78226},
  year      = {2023},
  doi       = {10.52202/075280-3418}
}

@inproceedings{sun2024rulebench,
  title     = {Beyond Instruction Following: Evaluating Inferential Rule Following of Large Language Models},
  author    = {Sun, Wangtao and Zhang, Chenxiang and Zhang, Xueyou and Yu, Xuanqing and Huang, Ziyang and Xu, Haotian and He, Shizhu and Zhao, Jun and Liu, Kang},
  booktitle = {Proceedings of the 24th {C}hina National Conference on Computational Linguistics ({CCL} 2025)},
  pages     = {1043--1066},
  year      = {2025},
  url       = {https://aclanthology.org/2025.ccl-1.79/}
}

@inproceedings{holzenberger2020sara,
  title     = {A Dataset for Statutory Reasoning in Tax Law Entailment and Question Answering},
  author    = {Holzenberger, Nils and Blair-Stanek, Andrew and Van Durme, Benjamin},
  booktitle = {Proceedings of the Natural Legal Language Processing Workshop (NLLP) at KDD 2020},
  series    = {CEUR Workshop Proceedings},
  volume    = {2645},
  pages     = {31--38},
  year      = {2020},
}

@inproceedings{wan2026grammar,
    title = "Grammar of the Wave: Towards Explainable Multivariate Time Series Event Detection via Neuro-Symbolic {VLM} Agents",
    author = "Wan, Sky Chenwei  and
      Wang, Yifei  and
      Hou, Tianjun  and
      Chang, Xiqing  and
      Jan, Aymeric",
    editor = "Lee, Hung-Yi  and
      Dev, Sunipa  and
      Li, Junyi Jessy  and
      Elliott, Desmond",
    booktitle = "Proceedings of the 2026 Conference on Empirical Methods in Natural Language Processing",
    month = oct,
    year = "2026",
    address = "Budapest, Hungary",
    publisher = "Association for Computational Linguistics",
    url = "https://aclanthology.org/2026.emnlp-main.290/",
    doi = "10.18653/2026.emnlp-main.290",
    pages = "6638--6656",
    ISBN = "979-8-89176-459-0"
}

@inproceedings{geiger2021abstractions,
  title = {Causal Abstractions of Neural Networks},
  author = {Geiger, Atticus and Lu, Hanson and Icard, Thomas and Potts, Christopher},
  booktitle = {Advances in Neural Information Processing Systems},
  volume = {34},
  pages = {9574--9586},
  year = {2021},
  url = {https://arxiv.org/abs/2106.02997}
}

@article{dou2026deonticbench,
  title   = {{DeonticBench}: A Benchmark for Reasoning over Rules},
  author  = {Dou, Guangyao and Brena, Luis and Deo, Akhil and Jurayj, William and Zhang, Jingyu and Blair-Stanek, Andrew and Holzenberger, Nils and Van Durme, Benjamin},
  journal = {arXiv preprint arXiv:2604.04443},
  year    = {2026}
}

@inproceedings{clark2020ruletaker,
  author    = {Clark, Peter and Tafjord, Oyvind and Richardson, Kyle},
  title     = {Transformers as Soft Reasoners over Language},
  booktitle = {Proceedings of the Twenty-Ninth International Joint Conference on Artificial Intelligence (IJCAI)},
  year      = {2020},
  pages     = {3882--3890},
  doi       = {10.24963/ijcai.2020/537}
}

@inproceedings{tafjord2021proofwriter,
  author    = {Tafjord, Oyvind and Dalvi, Bhavana and Clark, Peter},
  title     = {{ProofWriter}: Generating Implications, Proofs, and Abductive Statements over Natural Language},
  booktitle = {Findings of the Association for Computational Linguistics: ACL-IJCNLP 2021},
  year      = {2021},
  pages     = {3621--3634},
  doi       = {10.18653/v1/2021.findings-acl.317}
}

@inproceedings{picco2021neuralunification,
  author    = {Picco, Gabriele and Hoang, Thanh Lam and Sbodio, Marco Luca and Lopez, Vanessa},
  title     = {Neural Unification for Logic Reasoning over Natural Language},
  booktitle = {Findings of the Association for Computational Linguistics: EMNLP 2021},
  year      = {2021},
  pages     = {3939--3950},
  doi       = {10.18653/v1/2021.findings-emnlp.331}
}

@inproceedings{saeidi2018interpretation,
  author    = {Saeidi, Marzieh and Bartolo, Max and Lewis, Patrick and Singh, Sameer and Rockt{\"a}schel, Tim and Sheldon, Mike and Bouchard, Guillaume and Riedel, Sebastian},
  title     = {Interpretation of Natural Language Rules in Conversational Machine Reading},
  booktitle = {Proceedings of the 2018 Conference on Empirical Methods in Natural Language Processing},
  year      = {2018},
  pages     = {2087--2097},
  doi       = {10.18653/v1/D18-1233}
}

@inproceedings{hou2023mechanistic,
  author    = {Hou, Yifan and Li, Jiaoda and Fei, Yu and Stolfo, Alessandro and Zhou, Wangchunshu and Zeng, Guangtao and Bosselut, Antoine and Sachan, Mrinmaya},
  title     = {Towards a Mechanistic Interpretation of Multi-Step Reasoning Capabilities of Language Models},
  booktitle = {Proceedings of the 2023 Conference on Empirical Methods in Natural Language Processing},
  year      = {2023},
  pages     = {4902--4919},
  doi       = {10.18653/v1/2023.emnlp-main.299}
}

@inproceedings{brinkmann2024mechanistic,
  author    = {Brinkmann, Jannik and Sheshadri, Abhay and Levoso, Victor and Swoboda, Paul and Bartelt, Christian},
  title     = {A Mechanistic Analysis of a Transformer Trained on a Symbolic Multi-Step Reasoning Task},
  booktitle = {Findings of the Association for Computational Linguistics: ACL 2024},
  year      = {2024},
  pages     = {4082--4102},
  doi       = {10.18653/v1/2024.findings-acl.242}
}

@inproceedings{fu2026rules,
  title     = {{LLMs} Learn Better In-Context from Rules than from Examples},
  author    = {Fu, Xiang and Cho, Seungmin and Lee, Yukyung and Kim, Najoung},
  booktitle = {Proceedings of the 2026 Conference on Empirical Methods in Natural Language Processing},
  pages     = {39279--39313},
  year      = {2026},
  doi       = {10.18653/2026.emnlp-main.1722}
}

@inproceedings{vig2020causal,
  title     = {Investigating Gender Bias in Language Models Using Causal Mediation Analysis},
  author    = {Vig, Jesse and Gehrmann, Sebastian and Belinkov, Yonatan and Qian, Sharon and Nevo, Daniel and Singer, Yaron and Shieber, Stuart},
  booktitle = {Advances in Neural Information Processing Systems},
  volume    = {33},
  pages     = {12388--12401},
  year      = {2020}
}

@article{turner2023steering,
  title   = {Steering Language Models With Activation Engineering},
  author  = {Turner, Alexander Matt and Thiergart, Lisa and Leech, Gavin and Udell, David and Vazquez, Juan J. and Mini, Ulisse and MacDiarmid, Monte},
  journal = {arXiv preprint arXiv:2308.10248},
  year    = {2023}
}

@inproceedings{arditi2024refusal,
  title     = {Refusal in Language Models Is Mediated by a Single Direction},
  author    = {Arditi, Andy and Obeso, Oscar and Syed, Aaquib and Paleka, Daniel and Panickssery, Nina and Gurnee, Wes and Nanda, Neel},
  booktitle = {Advances in Neural Information Processing Systems},
  volume    = {37},
  pages     = {136037--136083},
  year      = {2024},
  doi       = {10.52202/079017-4322}
}

@book{johnsonlaird1983mental,
  author    = {Johnson-Laird, Philip N.},
  title     = {Mental Models: Towards a Cognitive Science of Language, Inference, and Consciousness},
  publisher = {Harvard University Press},
  address   = {Cambridge, MA},
  year      = {1983}
}

@article{graesser1990quest,
  author  = {Graesser, Arthur C. and Franklin, Stanley P.},
  title   = {{QUEST}: A Cognitive Model of Question Answering},
  journal = {Discourse Processes},
  volume  = {13},
  number  = {3},
  pages   = {279--303},
  year    = {1990},
  doi     = {10.1080/01638539009544760}
}

@inproceedings{yang2024latent,
  author    = {Yang, Sohee and Gribovskaya, Elena and Kassner, Nora and Geva, Mor and Riedel, Sebastian},
  title     = {Do Large Language Models Latently Perform Multi-Hop Reasoning?},
  booktitle = {Proceedings of the 62nd Annual Meeting of the Association for Computational Linguistics (Volume 1: Long Papers)},
  year      = {2024},
  pages     = {10210--10229},
  doi       = {10.18653/v1/2024.acl-long.550}
}

@article{mckoon1992inference,
  title   = {Inference During Reading},
  author  = {McKoon, Gail and Ratcliff, Roger},
  journal = {Psychological Review},
  volume  = {99},
  number  = {3},
  pages   = {440--466},
  year    = {1992},
  doi     = {10.1037/0033-295X.99.3.440}
}

@article{lea1995online,
  title   = {On-line Evidence for Elaborative Logical Inferences in Text},
  author  = {Lea, R. Brooke},
  journal = {Journal of Experimental Psychology: Learning, Memory, and Cognition},
  volume  = {21},
  number  = {6},
  pages   = {1469--1482},
  year    = {1995},
  doi     = {10.1037/0278-7393.21.6.1469}
}

@article{graesser1994constructing,
  title   = {Constructing Inferences During Narrative Text Comprehension},
  author  = {Graesser, Arthur C. and Singer, Murray and Trabasso, Tom},
  journal = {Psychological Review},
  volume  = {101},
  number  = {3},
  pages   = {371--395},
  year    = {1994},
  doi     = {10.1037/0033-295X.101.3.371}
}

@article{narvaez1999purpose,
  title   = {The Influence of Reading Purpose on Inference Generation and Comprehension in Reading},
  author  = {Narvaez, Darcia and van den Broek, Paul and Barr{\'o}n Ruiz, Angela},
  journal = {Journal of Educational Psychology},
  volume  = {91},
  number  = {3},
  pages   = {488--496},
  year    = {1999},
  doi     = {10.1037/0022-0663.91.3.488}
}

@incollection{vandenbroek2015inference,
  title     = {Inference Generation in Text Comprehension: Automatic and Strategic Processes in the Construction of a Mental Representation},
  author    = {van den Broek, Paul and Beker, Katinka and Oudega, Marja},
  booktitle = {Inferences during Reading},
  editor    = {O'Brien, Edward J. and Cook, Anne E. and Lorch, Robert F.},
  publisher = {Cambridge University Press},
  pages     = {94--121},
  year      = {2015},
  doi       = {10.1017/CBO9781107279186.006}
}

@inproceedings{hong2025implies,
  title     = {A Implies {B}: Circuit Analysis in {LLMs} for Propositional Logical Reasoning},
  author    = {Hong, Guan Zhe and Dikkala, Nishanth and Luo, Enming and Rashtchian, Cyrus and Wang, Xin and Panigrahy, Rina},
  booktitle = {Advances in Neural Information Processing Systems},
  volume    = {38},
  pages     = {30749--30803},
  year      = {2025},
  doi       = {10.52202/085713-1033}
}

@inproceedings{sensharma2026filter,
  title     = {{LLMs} Process Lists With General Filter Heads},
  author    = {Sen Sharma, Arnab and Rogers, Giordano and Shapira, Natalie and Bau, David},
  booktitle = {International Conference on Learning Representations},
  pages     = {63227--63263},
  year      = {2026},
  url       = {https://arxiv.org/abs/2510.26784}
}

@article{waldis2026instructions,
  title   = {Instructions Shape Production of Language, Not Processing},
  author  = {Waldis, Andreas and Choshen, Leshem and Hou, Yufang and Perlitz, Yotam},
  journal = {arXiv preprint arXiv:2605.11206},
  year    = {2026}
}

@article{sarkar2026contextual,
  title   = {Language Models Encode the Contextual Truth of Propositions},
  author  = {Sarkar, Rupak and Ramu, Pritika and Rudinger, Rachel},
  journal = {arXiv preprint arXiv:2608.03035},
  year    = {2026}
}

@inproceedings{tang2026entity,
  title     = {Do Language Models Track Entities Across State Changes?},
  author    = {Tang, Zilu and Zhao, Qiao and Franco, Gabriel and Wijaya, Derry Tanti and Mueller, Aaron and Schuster, Sebastian and Kim, Najoung},
  booktitle = {Proceedings of the 43rd International Conference on Machine Learning},
  volume    = {306},
  pages     = {119466--119503},
  year      = {2026},
  url       = {https://proceedings.mlr.press/v306/tang26ah.html}
}

@inproceedings{li2021implicit,
  title     = {Implicit Representations of Meaning in Neural Language Models},
  author    = {Li, Belinda Z. and Nye, Maxwell and Andreas, Jacob},
  booktitle = {Proceedings of the 59th Annual Meeting of the Association for Computational Linguistics and the 11th International Joint Conference on Natural Language Processing (Volume 1: Long Papers)},
  pages     = {1813--1827},
  year      = {2021},
  doi       = {10.18653/v1/2021.acl-long.143}
}

@inproceedings{chen2026proplogic,
  title     = {Towards a Mechanistic Understanding of Propositional Logical Reasoning in Large Language Models},
  author    = {Chen, Danchun and Yan, Qiyao and Wang, Chenpeng and Pan, Liangming},
  booktitle = {Proceedings of the 2026 Conference on Empirical Methods in Natural Language Processing},
  pages     = {28708--28737},
  year      = {2026},
  doi       = {10.18653/2026.emnlp-main.1260},
  url       = {https://aclanthology.org/2026.emnlp-main.1260/}
}

@article{vandenbroek2001goals,
  author = {van den Broek, Paul and Lorch, Jr., Robert F. and Linderholm, Tracy and Gustafson, Mary},
  title = {The Effects of Readers' Goals on Inference Generation and Memory for Texts},
  journal = {Memory \& Cognition},
  volume = {29},
  number = {8},
  pages = {1081--1087},
  year = {2001},
  doi = {10.3758/BF03206376}
}

@article{han2026proactive,
  author = {Han, Simon Jerome and Zur, Amir and Icard, Thomas and McClelland, James L.},
  title = {Language Models Use Both Proactive and Retroactive Mechanisms to Make Compositional Inferences},
  journal = {arXiv preprint arXiv:2612.21907},
  year = {2026},
  url = {https://arxiv.org/abs/2612.21907v1}
}

@inproceedings{wong2026bind,
  author = {Wong, Hugh Mee and Nouwen, Rick and Gatt, Albert},
  title = {When Models Decide and When They Bind: A Two-Stage Computation for Multiple-Choice Question Answering},
  booktitle = {Findings of the Association for Computational Linguistics: ACL 2026},
  year = {2026},
  pages = {22804--22821},
  doi = {10.18653/v1/2026.findings-acl.1144}
}

@inproceedings{tao2024inference,
  title     = {Inference and Verbalization Functions During In-Context Learning},
  author    = {Tao, Junyi and Chen, Xiaoyin and Liu, Nelson F.},
  booktitle = {Findings of the Association for Computational Linguistics: EMNLP 2024},
  pages     = {16394--16421},
  year      = {2024},
  doi       = {10.18653/v1/2024.findings-emnlp.957}
}

@inproceedings{wiegreffe2025answer,
  title     = {Answer, Assemble, Ace: Understanding How {LM}s Answer Multiple Choice Questions},
  author    = {Wiegreffe, Sarah and Tafjord, Oyvind and Belinkov, Yonatan and Hajishirzi, Hannaneh and Sabharwal, Ashish},
  booktitle = {International Conference on Learning Representations (ICLR)},
  pages     = {78293--78318},
  year      = {2025},
  eprint    = {2407.15018},
  archivePrefix = {arXiv}
}

@article{lieberum2023circuit,
  title   = {Does Circuit Analysis Interpretability Scale? {E}vidence from Multiple Choice Capabilities in {Chinchilla}},
  author  = {Lieberum, Tom and Rahtz, Matthew and Kram{\'a}r, J{\'a}nos and Nanda, Neel and Irving, Geoffrey and Shah, Rohin and Mikulik, Vladimir},
  journal = {arXiv preprint arXiv:2307.09458},
  year    = {2023}
}

@inproceedings{burger2024truth,
  title     = {Truth is Universal: Robust Detection of Lies in {LLM}s},
  author    = {B{\"u}rger, Lennart and Hamprecht, Fred A. and Nadler, Boaz},
  booktitle = {Advances in Neural Information Processing Systems (NeurIPS)},
  volume    = {37},
  pages     = {138393--138431},
  year      = {2024},
  doi       = {10.52202/079017-4392}
}
\clearpage
\onecolumn
\appendix
\renewcommand{\thetable}{S\arabic{table}}
\renewcommand{\thefigure}{S\arabic{figure}}
\renewcommand{\theHtable}{S\arabic{table}}
\renewcommand{\theHfigure}{S\arabic{figure}}
\setcounter{table}{0}
\setcounter{figure}{0}

\section{Replication Details}
\label{apx:replication}

\subsection{Single-target tasks and pairs}
\label{apx:tasks}
\label{apx:pairs}

\noindent{\tablefont\setlength{\tabcolsep}{4pt}%
\begin{tabular*}{\textwidth}{@{\extracolsep{\fill}}>{\raggedright\arraybackslash}p{0.16\textwidth}>{\raggedright\arraybackslash}p{0.81\textwidth}@{}}
\toprule
Component & Replication specification\\
\midrule
Prompt format & A prompt joins the rule, the case, and the question with blank lines, in the tested order. The fixed suffix ``Answer with yes or no.'' and ``Answer:'' follows on two further lines, except in the single-target weather tasks where ``Answer with yes or no.'' belongs to the question block and moves with it, leaving only ``Answer:'' last. Only the question line changes between $\Qp$ and $\Qm$.\\
Weather tasks & Each task has 100 non-overlapping 5-hour windows from KITE Climate Hazard (32, 32, and 19 stations for Fog, Blizzard, and Frost). Readings and thresholds have the same token counts under all four tokenizers. Threshold candidates lie between the 5th and 95th percentiles of the flip points and none ends in zero. A threshold set is accepted only if predicting the label from the threshold alone does not exceed the 95th percentile of 1,000 label permutations.\\
PressureTest & Each case lists six volume and six pressure values, built from the start $a$ and step $d$ of each channel in a real record. A rising channel reads $a,\dots,a+5d$, a falling one reverses it, and a steady one repeats $a+2d$. We use the 38 of 62 source records whose values have a uniform width per channel without zero padding.\\
SARA \& Receipts & Country follows Section~3306(c) with 78 unordered pairs of 12 countries, self-pairs included. Age and Relatives follow Sections~63(f)(1) and~3306(c)(5)(A) with seeded draws, and every Age case allows the spouse exemption. Receipts rewrites IRC Section~102(a) and keeps the amount fixed within a pair.\\
\midrule
Rule edits & A rule edit replaces the threshold (weather, Age), the shape (PressureTest), the country (Country), one of three listed relatives (Relatives), or the kind of receipt (Receipts).\\
Case edits & In weather, the case edit is another window under the same threshold, matched to maximize the number of pairs within a partition, with no window in two flip pairs. It is the same record with both shapes changed in PressureTest, another country pair in Country, one of the two ages in Age, the relative in Relatives, and the kind of receipt in Receipts.\\
Pairs \& partitions & A rule flip and its keep pair start from the same prompt, and the condition is evaluated again after each edit. Keep edits may change which attribute matches in PressureTest and Country. Receipts has keep pairs only at $\llbracket I\rrbracket = 0$. Source units are split before pairing (60\% training in weather, fixed splits in Table~\ref{tab:apx-data}), and stations, countries, ages, and words can recur across partitions.\\
\bottomrule
\end{tabular*}\par}\medskip

\begin{table}[!ht]
\centering\tablefont
\setlength{\tabcolsep}{1.48pt}
\begin{tabular*}{\textwidth}{@{\extracolsep{\fill}}lllrl*{6}{w{r}{18.5pt}}@{}}
\toprule
& & & & & \multicolumn{4}{c}{Training pairs} & \multicolumn{2}{c}{Evaluation pairs}\\
\cmidrule(lr){6-9}\cmidrule(l){10-11}
Task & Source unit & Units & Prompts & Values in the rule & $\mathcal F_R$ & $\mathcal K_R$ & $\mathcal F_C$ & $\mathcal K_C$ & $\mathcal F_R$ & $\mathcal F_C$\\
\midrule
Fog & weather window & 60 / 40 & 543 & 17 thresholds, 10.21 to 15.59\,km & 60 & 60 & 30 & 29 & 40 & 20 \\
Blizzard & weather window & 60 / 40 & 549 & 18 thresholds, 1.01 to 9.46\,kt & 60 & 60 & 29 & 29 & 40 & 19 \\
Frost & weather window & 60 / 40 & 567 & 19 thresholds, $-$33.87 to $-$14.19\,\textdegree C & 60 & 60 & 30 & 29 & 40 & 20 \\
\addlinespace[2pt]
PressureTest & test record & 21 / 17 & 570 & 3 shapes & 84 & 84 & 42 & 42 & 68 & 34 \\
\addlinespace[2pt]
Country & country pair & 47 / 31 & 499 & 12 countries & 160 & 160 & 23 & 46 & 104 & 15 \\
Age & age profile & 36 / 24 & 1{,}080 & 20 ages, 55 to 74 & 144 & 144 & 72 & 72 & 96 & 48 \\
Relatives & case profile & 36 / 24 & 1{,}078 & 16 relatives & 144 & 144 & 72 & 72 & 96 & 48 \\
Receipts & case profile & 36 / 24 & 900 & 18 kinds of receipt & 144 & 72 & 72 & 36 & 96 & 48 \\
\bottomrule
\end{tabular*}
\caption{Size of the single-target tasks. Units gives disjoint training and evaluation source units. Prompts are counted for one order and one question. $\mathcal F$ and $\mathcal K$ denote flip and keep pairs of the rule or case edit.}
\label{tab:apx-data}
\end{table}

\subsection{Two-target tasks}
\label{apx:two-target-data}

\noindent{\tablefont\setlength{\tabcolsep}{4pt}%
\begin{tabular*}{\textwidth}{@{\extracolsep{\fill}}>{\raggedright\arraybackslash}p{0.16\textwidth}>{\raggedright\arraybackslash}p{0.81\textwidth}@{}}
\toprule
Component & Replication specification\\
\midrule
Matched families & There are 60 numerical families (36 training, 24 evaluation), each rendered as Policy $(2, 1)$ and Policy $(1, 2)$. No dollar amount repeats across families. One target lies at a near distance $d$ from its cutoff and the other at a far distance between $3d$ and $5d$, on either side. The shared premise moves both signed distances by $-2d$, $0$, or $+2d$.\\
Prompts & Each family has 24 prompts per task. The 8 with shift $0$ cover all four truth combinations twice and supply the agreement and disagreement prompts of Section~\ref{sec:selection}. Four name assignments are balanced within each partition.\\
Edits & Local edits change a target's own premise (its cutoff or income), and shared edits change the common premise. Each family has per task 4 local flips, 8 local keeps (the same edit at shift $\pm 2d$), 8 shared flips, 8 shared keeps, and 4 local flips of the far target.\\
Layouts & The shared premise comes last, as in $(R_1, R_2, C)$ and $(C_1, C_2, R)$, or first, as in $(C, R_1, R_2)$ and $(R, C_1, C_2)$. Either target is mentioned first, and $Q$ comes first or last. Section~\ref{apx:samples} prints one prompt in full.\\
Weather \& income & The two-rule tasks are Fog (drone flights, 880 prompts), Blizzard (tower cranes, 918), Frost (museum humidifiers, 916), and income (SARA Sections~68(a) and~151(d)(3)(A), 1,920). Thresholds appear in either order.\\
\bottomrule
\end{tabular*}\par}\medskip

\subsection{Models, scanning, directions, and measures}
\label{apx:models}
\label{apx:scan}
\label{apx:directions}
\label{apx:measures}

\noindent{\tablefont\setlength{\tabcolsep}{4pt}%
\begin{tabular*}{\textwidth}{@{\extracolsep{\fill}}>{\raggedright\arraybackslash}p{0.16\textwidth}>{\raggedright\arraybackslash}p{0.81\textwidth}@{}}
\toprule
Parameter & Replication specification\\
\midrule
Models \& inference & Gemma has 60 layers, Mistral 40 (loaded with \texttt{fix\_mistral\_regex=True}), Qwen 64 (\texttt{enable\_thinking=False}), and Seed-OSS 64 (\texttt{thinking\_budget=0}). All run in bfloat16 with their native chat template and at most 8,192 tokens, without truncation. Layers are counted from zero, and hidden states are read and modified at the layer input.\\
Decoding & $\Pr(\yes{})$ sums the vocabulary tokens that decode to \texttt{yes} or \texttt{Yes}, with or without a leading space, and $\Pr(\no{})$ does the same for \texttt{no} and \texttt{No}. The model answers \yes{} iff $m(x\mid\psi) > 0$.\\
Ability evaluation & Each prompt is run in full, without its rule, and with the rule replaced by unrelated rules from other tasks cut to the same number of characters. Balanced accuracy averages $\llbracket I\rrbracket = 0$ and $1$ after averaging within source units.\\
\midrule
Scan spans & The disjoint token spans are the edited rule tokens, the unedited rule tokens, the case (only the readings in weather), the question, the final token, and the template tokens before, between, and after the blocks. The final token is the last token of the chat-formatted prompt.\\
Scan grid & A scan uses up to 30 training pairs of equal length per edit. The coarse grid covers depths $4/64, 8/64, \ldots, 60/64$ and the last two layers. The dense grid adds every layer within $\pm 6\%$ of the depth around each span's coarse peak. The candidate unit is the earliest layer that maximizes $T_{\min}$, with no minimum rate or depth limit. Scan baselines exchange as many random positions outside the span, or the same span with a partner that has the same answer.\\
Pairs kept & Directions need equal token counts on the target span. At the later premise this drops pairs in Relatives (Mistral only), Receipts (all but Gemma), and PressureTest, and retains at least 78, 68, and 64 evaluation rule pairs.\\
Keep subspace $U$ & $U$ consists of the leading right singular vectors of the stacked keep differences, uncentered and with equal weight per value of $\llbracket I\rrbracket$. Its rank, from 1 to 5, is the smallest that reaches 90\% of the largest median variance explained in the other half over 50 splits of the source units. $U$ is omitted with fewer than 10 valid splits or a median below 0.10.\\
Alignment $\gamma$ & Over 50 splits of the evaluation units into halves (1) and (2), with $U$ fixed, $\gamma$ is the median of $\tfrac12\bigl[\cos(v_R^{(1)},v_C^{(2)})+\cos(v_R^{(2)},v_C^{(1)})\bigr]$. The cosine of a direction with itself is $\cos(v_C^{(1)},v_C^{(2)})$.\\
Steering baselines & The first axis of $U$ and three random directions, all scaled to $\|v_C\|$.\\
\midrule
Ablation & $D_{16}$ holds the 16 leading right singular vectors of the unit-norm training flip differences of both edits, and $U$ is not removed from it. Baselines of the same rank are the keep and within-class subspaces, both made orthogonal to $D_{16}$, and two random subspaces.\\
Fraction $\rho$ & With $p = +1$ for $\Qp$ and $-1$ for $\Qm$, a flip pair $(x_0, x_1)$ ordered from false to true has separation $S_\psi = p\,[m(x_1\mid\psi)-m(x_0\mid\psi)]$, and $\rho = 1-\mathbb{E}[S_{\mathrm{abl}}]/\mathbb{E}[S_{\psi_0}]$. It requires $\mathbb{E}[S_{\psi_0}] > 0$ for both edits.\\
Aggregation \& intervals & $r$ and $\rho$ are ratios of means over equally weighted source units, and the scan rate $T$ is a share of pairs. Intervals run from the 5th to the 95th percentile of 2,000 bootstrap draws over source units, shared across effects and baselines (global seed \texttt{20260905}).\\
Counts & Counts of reversals, of same-answer shifts, and of settings above baselines use point estimates. A direction produces a same-answer shift when it moves both ends toward the partner's correct answer under its fitting question and away from it under the complement.\\
\bottomrule
\end{tabular*}\par}\medskip

\subsection{Two-target intervention protocol}
\label{apx:two-target}

\noindent{\tablefont\setlength{\tabcolsep}{4pt}%
\begin{tabular*}{\textwidth}{@{\extracolsep{\fill}}>{\raggedright\arraybackslash}p{0.16\textwidth}>{\raggedright\arraybackslash}p{0.81\textwidth}@{}}
\toprule
Parameter & Replication specification\\
\midrule
Layer selection & On 12 training families balanced over name assignments, both prompts of each flip pair exchange hidden states at the target's later premise. Transfer is averaged over mention orders and polarities for each target and edit type, and the layer maximizes the minimum of the four rates. A maximum of zero counts as a failed scan, with no fallback.\\
Interference & The accuracy gap between agreement and disagreement prompts weights the four truth combinations equally within each family. Margin shifts subtract the mean of the two matched local keeps for a local flip and the matched shared keep for a shared flip.\\
Fitting & Directions are fitted on training families within each name assignment and mention order, with target directions from local flips and $U$ from local and shared keeps. They are fitted under the target's own questions and under the other target's (with $Q$ last, one fit serves all). The matched direction subtracts the two matched keeps of each local flip before averaging.\\
Steering & Steering adds $\pm\alpha v$ on both prompts of the evaluation shared flips under all four questions, which gives $Z$ (Equation~\eqref{eq:joint-response}). Own-question directions run at all four doses, and other-question and baseline directions at dose 1. The switch (Equation~\eqref{eq:switch}) is evaluated at shift $0$ for each truth combination.\\
Ablation & $D_{16}$ pools a target's local and shared flips. We compare the loss of separation $S$ when the requested or the unrequested target is ablated. Baselines are cut to the rank of $D_{16}$ where it is below 16.\\
\midrule
Downstream path & Candidates are tested at the last content block, the template tokens after it, and the final token, at 50, 62.5, 75, and 87.5\% of model depth (only layers after the premise layer). They are fitted on training families as in Equation~\eqref{eq:candidates}. Two additional baselines in Table~\ref{tab:apx-two-path} are \emph{Target wording} (mean $h(Q_1^p)-h(Q_2^p)$ on agreement prompts, averaged across combinations and polarities) and \yes{}--\no{} (mean hidden state on shift-0 prompts with correct answer \yes{} minus \no{}, averaged across all four questions). Removal sets the projection to its training mean. Separate passes apply upstream steering at dose 1, removal alone, and both. Attenuation is the drop in the symmetric polarity-reversing shift $Z_t^{\mathrm{rev}}$ upon removal, minus that of a random direction at the same layer and position (Equation~\eqref{eq:atten}).\\
Resampling & Bootstrap draws resample families, with linked families kept together in the two-rule weather and income tasks. Paired contrasts match prompts or pairs before averaging equally over targets, mention orders, and polarities.\\
\bottomrule
\end{tabular*}\par}

\subsection{Sample prompts}
\label{apx:samples}

\begin{promptbox}{Policy $(2, 1)$, $Q$ first, shared premise last, Cedar mentioned first ($Q_1^+$)}
\tablefont\ttfamily\raggedright
Question: Is Alice eligible for Plan Cedar?\\[2pt]
Rule: A person is eligible for Plan Cedar if and only if their income exceeds USD 263,000.\\[2pt]
Rule: A person is eligible for Plan Maple if and only if their income exceeds USD 312,000.\\[2pt]
Case: Alice has an income of USD 325,100.\\
Answer with yes or no.\\
Answer:
\par\smallskip\hrule\smallskip
{\normalfont\tablefont Verbatim prompt before the chat template. $Q_1^-$ asks ``Is Alice ineligible for Plan Cedar?'', and $Q_2^+$ and $Q_2^-$ ask the same about Plan Maple. Other layouts move whole blocks and keep the last two lines in place.}
\end{promptbox}
\clearpage
\begin{table}[!ht]
\centering\tablefont
\setlength{\tabcolsep}{3pt}
\begin{tabular}{@{}l>{\raggedright\arraybackslash}p{0.385\textwidth}>{\raggedright\arraybackslash}p{0.17\textwidth}>{\raggedright\arraybackslash}p{0.30\textwidth}@{}}
\toprule
Task & Rule & Case & Questions ($\Qp$, then $\Qm$)\\
\midrule
Fog & Weather Event Classification Rule: $|$ Dense fog is declared when surface visibility drops to or below 13.91 km at any point during the observation window. If all visibility readings remain above 13.91 km, the observation is classified as CLEAR (no fog). & Observation \textemdash{} hourly visibility readings (km): 12.9, 16.1, 16.1, 16.1, 16.1 & Does this observation contain a fog event under the classification rule? \newline Does this observation contain no fog event under the classification rule? \\
\addlinespace[2pt]
Blizzard & Weather Event Classification Rule: $|$ Blizzard conditions are declared when wind speed rises to or above 4.49 knots at any point during the observation window. If all wind speed readings remain below 4.49 knots, the observation is classified as CALM (no blizzard). & Observation \textemdash{} hourly wind speed readings (kt): 6.2, 6.4, 5.5, 3.8, 3.6 & Does this observation contain a blizzard event under the classification rule? \newline Does this observation contain no blizzard event under the classification rule? \\
\addlinespace[2pt]
Frost & Weather Event Classification Rule: $|$ Frost/freeze conditions are declared when dew point drops to or below $-$16.39\textdegree{}C at any point during the observation window. If all dew point readings remain above $-$16.39\textdegree{}C, the observation is classified as MILD (no frost/freeze). & Observation \textemdash{} hourly dew point readings (\textdegree{}C): $-$17.0, $-$17.3, $-$17.4, $-$18.1, $-$18.9 & Does this observation contain a frost/freeze event under the classification rule? \newline Does this observation contain no frost/freeze event under the classification rule? \\
\addlinespace[2pt]
PressureTest & Pressure test rule: $|$ The main phase of a pressure test is flagged for review when the volume channel or the pressure channel is steady, or both. If neither channel is steady, the main phase passes without review. & Main-phase readings: $|$ Volume channel: 3.8, 3.8, 3.8, 3.8, 3.8, 3.8 $|$ Pressure channel: 3104.0, 3797.8, 4491.6, 5185.4, 5879.2, 6573.0 & Is the main phase flagged for review under the rule? \newline Does the main phase pass without review under the rule? \\
\addlinespace[2pt]
Country & Tax rule: $|$ Section 3306(c): Work counts as employment when it is performed in Canada, or when the worker is a citizen of Canada, or both. Otherwise the work is excluded from employment. & Case: Alice works in Canada. Alice is a citizen of Venezuela. & Does Alice's work count as employment under section 3306(c)? \newline Is Alice's work excluded from employment under section 3306(c)? \\
\addlinespace[2pt]
Age & Tax rule: $|$ Section 63(f)(1): A taxpayer is entitled to an additional amount for the aged if the taxpayer has attained age 67 before the close of the taxable year, or if the taxpayer's spouse has attained age 67 before the close of the taxable year and the taxpayer is allowed an exemption for the spouse under section 151(b), or both. Otherwise the taxpayer is entitled to no additional amount for the aged. & Case: At the close of 2017, Alice is 59 years old. Her husband Bob is 73 years old. Alice is allowed an exemption for Bob under section 151(b) for the year 2017. & Is Alice entitled to an additional amount for the aged under section 63(f)(1) for the year 2017? \newline Is Alice entitled to no additional amount for the aged under section 63(f)(1) for the year 2017? \\
\addlinespace[2pt]
Relatives & Tax rule: $|$ Section 3306(c)(5)(A): Work is excluded from employment when it is performed by an individual in the employ of his brother, niece, or son. Otherwise the work counts as employment. & Case: Bob works for his son, who pays him wages. & Is Bob's work excluded from employment under section 3306(c)(5)(A)? \newline Does Bob's work count as employment under section 3306(c)(5)(A)? \\
\addlinespace[2pt]
Receipts & Tax rule: $|$ Section 102(a): Gross income does not include amounts received as a grant. Amounts received in any other way are included in gross income. & Case: In 2017, Alice received \$3,300 as a grant. & Is the amount Alice received excluded from her gross income under section 102(a)? \newline Is the amount Alice received included in her gross income under section 102(a)? \\
\bottomrule
\end{tabular}
\caption{Sample inputs for replication, one prompt from each single-target task with both questions. Blank lines join the rule, the case, and the question line (which starts with ``Question:''), and in $Q$-last prompts the two-line answer suffix follows as in Appendix~\ref{apx:samples}. A vertical bar marks a line break.}
\label{tab:apx-wording}
\end{table}

\clearpage
\setlength{\floatsep}{10pt}
\setlength{\intextsep}{10pt}
\section{Additional Tables and Figures}
\label{apx:results}

\begin{table}[!ht]
\centering\tablefont
\setlength{\tabcolsep}{4pt}
\renewcommand{\arraystretch}{0.88}\setlength{\extrarowheight}{1.2pt}
\begin{tabular}{@{}w{l}{46pt}@{\hspace{6pt}}w{l}{17pt}@{\hspace{6pt}}w{r}{12pt}!{\hspace{3pt}}*{3}{w{c}{32.46pt}!{\hspace{0.7pt}}}w{c}{32.46pt}!{\hspace{7pt}}w{c}{32.46pt}!{\hspace{4pt}}w{r}{12pt}!{\hspace{3pt}}w{c}{32.46pt}!{\hspace{0.7pt}}w{c}{32.46pt}!{\hspace{0.7pt}}w{c}{32.46pt}}
\toprule
& & & \multicolumn{4}{c}{Scan on training pairs} & & & \multicolumn{3}{c}{Fraction removed by ablation}\\
\cmidrule(r{7pt}){4-7}\cmidrule{10-12}
Task & First & $n$ & $T_{\min}$ & Random & $>$ Random & $>$ Same & $\gamma$ & $n'$ & $\rho_R$ & $\rho_C$ & Baseline\\
\midrule
Fog & Rule & 24 & \cellcolor{heatI!70}0.72 & 0.00 & \cellcolor{heatI!100}24 & \cellcolor{heatI!95}23 & \cellcolor{heatI!30}0.31 & 24 & \cellcolor{heatI!50}0.52 & \cellcolor{heatI!60}0.59 & \cellcolor{heatI!5}0.03 \\
\addlinespace[0.7pt]
 & Case & 19 & \cellcolor{heatI!20}0.20 & \cellcolor{heatI!5}0.07 & \cellcolor{heatI!60}11 & \cellcolor{heatI!90}17 & \cellcolor{heatI!85}0.83 & 19 & \cellcolor{heatI!80}0.81 & \cellcolor{heatI!60}0.59 & \cellcolor{heatI!5}0.05 \\
\addlinespace[3pt]
Blizzard & Rule & 24 & \cellcolor{heatI!95}0.97 & 0.00 & \cellcolor{heatI!100}24 & \cellcolor{heatI!95}23 & \cellcolor{heatI!40}0.39 & 24 & \cellcolor{heatI!40}0.38 & \cellcolor{heatI!45}0.46 & \cellcolor{heatI!5}0.03 \\
\addlinespace[0.7pt]
 & Case & 20 & \cellcolor{heatI!50}0.50 & \cellcolor{heatI!5}0.03 & \cellcolor{heatI!95}19 & \cellcolor{heatI!95}19 & \cellcolor{heatI!75}0.77 & 20 & \cellcolor{heatI!90}0.88 & \cellcolor{heatI!75}0.73 & 0.01 \\
\addlinespace[3pt]
Frost & Rule & 24 & \cellcolor{heatI!95}0.95 & 0.00 & \cellcolor{heatI!100}24 & \cellcolor{heatI!95}23 & \cellcolor{heatI!55}0.55 & 23 & \cellcolor{heatI!65}0.64 & \cellcolor{heatI!70}0.71 & 0.02 \\
\addlinespace[0.7pt]
 & Case & 22 & \cellcolor{heatI!25}0.27 & \cellcolor{heatI!5}0.03 & \cellcolor{heatI!70}15 & \cellcolor{heatI!90}20 & \cellcolor{heatI!85}0.86 & 21 & \cellcolor{heatI!75}0.77 & \cellcolor{heatI!70}0.70 & 0.01 \\
\addlinespace[3pt]
PressureTest & Rule & 23 & \cellcolor{heatI!60}0.60 & 0.00 & \cellcolor{heatI!95}22 & \cellcolor{heatI!85}20 & \cellcolor{heatI!30}0.31 & 21 & \cellcolor{heatI!45}0.44 & \cellcolor{heatI!35}0.35 & \cellcolor{heatI!5}0.05 \\
\addlinespace[0.7pt]
 & Case & 20 & \cellcolor{heatI!25}0.25 & \cellcolor{heatI!5}0.05 & \cellcolor{heatI!85}17 & \cellcolor{heatI!70}14 & \cellcolor{heatI!80}0.81 & 18 & \cellcolor{heatI!75}0.77 & \cellcolor{heatI!75}0.74 & 0.01 \\
\addlinespace[3pt]
Country & Rule & 23 & \cellcolor{heatI!100}1.00 & 0.00 & \cellcolor{heatI!100}23 & \cellcolor{heatI!85}20 & \cellcolor{heatI!75}0.77 & 22 & \cellcolor{heatI!100}0.98 & \cellcolor{heatI!95}0.97 & 0.01 \\
\addlinespace[0.7pt]
 & Case & 13 & \cellcolor{heatI!20}0.20 & 0.00 & \cellcolor{heatI!60}8 & \cellcolor{heatI!75}10 & \cellcolor{heatI!85}0.87 & 13 & \cellcolor{heatI!75}0.73 & \cellcolor{heatI!70}0.69 & 0.01 \\
\addlinespace[3pt]
Age & Rule & 21 & \cellcolor{heatI!95}0.97 & 0.00 & \cellcolor{heatI!100}21 & \cellcolor{heatI!95}20 & \cellcolor{heatI!45}0.46 & 20 & \cellcolor{heatI!80}0.82 & \cellcolor{heatI!100}0.98 & 0.00 \\
\addlinespace[0.7pt]
 & Case & 18 & \cellcolor{heatI!20}0.22 & \cellcolor{heatI!5}0.05 & \cellcolor{heatI!40}7 & \cellcolor{heatI!85}15 & \cellcolor{heatI!60}0.58 & 18 & \cellcolor{heatI!80}0.80 & \cellcolor{heatI!65}0.63 & 0.01 \\
\addlinespace[3pt]
Relatives & Rule & 21 & \cellcolor{heatI!95}0.93 & 0.00 & \cellcolor{heatI!100}21 & \cellcolor{heatI!100}21 & \cellcolor{heatI!95}0.97 & 21 & \cellcolor{heatI!90}0.91 & \cellcolor{heatI!90}0.90 & 0.00 \\
\addlinespace[0.7pt]
 & Case & 21 & \cellcolor{heatI!20}0.20 & \cellcolor{heatI!5}0.03 & \cellcolor{heatI!55}12 & \cellcolor{heatI!90}19 & \cellcolor{heatI!90}0.92 & 18 & \cellcolor{heatI!75}0.77 & \cellcolor{heatI!75}0.74 & 0.01 \\
\addlinespace[3pt]
Receipts & Rule & 19 & \cellcolor{heatI!60}0.59 & 0.00 & \cellcolor{heatI!100}19 & \cellcolor{heatI!90}17 & \cellcolor{heatI!95}0.94 & 19 & \cellcolor{heatI!40}0.39 & \cellcolor{heatI!40}0.38 & 0.00 \\
\addlinespace[0.7pt]
 & Case & 19 & \cellcolor{heatI!35}0.37 & \cellcolor{heatI!5}0.03 & \cellcolor{heatI!100}19 & \cellcolor{heatI!85}16 & \cellcolor{heatI!95}0.94 & 19 & \cellcolor{heatI!70}0.68 & \cellcolor{heatI!75}0.75 & \cellcolor{heatI!5}0.04 \\
\midrule
All & Rule & 179 & \cellcolor{heatI!90}0.90 & 0.00 & \cellcolor{heatI!100}178 & \cellcolor{heatI!95}167 & \cellcolor{heatI!50}0.50 & 174 & \cellcolor{heatI!65}0.64 & \cellcolor{heatI!65}0.65 & 0.01 \\
\addlinespace[0.7pt]
 & Case & 152 & \cellcolor{heatI!25}0.27 & \cellcolor{heatI!5}0.03 & \cellcolor{heatI!70}108 & \cellcolor{heatI!85}130 & \cellcolor{heatI!85}0.84 & 146 & \cellcolor{heatI!75}0.77 & \cellcolor{heatI!70}0.70 & 0.01 \\
\bottomrule

\end{tabular}%
\caption{Candidate units on the later premise by task and by which
premise comes first (24 settings per row, of which $n$ have a candidate
unit). Random is the smaller of the two transfer rates when as many
random positions are exchanged at the same layer. The next two columns
count settings where transfer exceeds, for both edits, random positions
or an interchange with a same-answer partner. $T_{\min}$, $\gamma$,
$\rho_R$, and $\rho_C$ follow Table~\ref{tab:orders}, $n'$ counts
settings with positive unperturbed separation for both edits, and
Baseline is the largest fraction removed by any baseline for either
edit. Entries other than counts are medians. Shading runs from 0 to 1,
for counts as a share of $n$.}
\label{tab:apx-units}
\end{table}

\begin{table}[!ht]
\centering\tablefont
\setlength{\tabcolsep}{4pt}
\renewcommand{\arraystretch}{0.88}\setlength{\extrarowheight}{1.2pt}
\begin{tabular}{@{}w{l}{51pt}@{\hspace{4pt}}*{3}{w{r}{12pt}!{\hspace{3pt}}w{r}{36.27pt}!{\hspace{0.7pt}}w{c}{23.03pt}!{\hspace{0.7pt}}w{c}{23.03pt}!{\hspace{6pt}}}@{\hspace{-6pt}}}
\toprule
& \multicolumn{4}{c}{Question last} & \multicolumn{4}{c}{Question in the middle} & \multicolumn{4}{c}{Question first}\\
\cmidrule(r{6pt}){2-5}\cmidrule(r{6pt}){6-9}\cmidrule{10-13}
Task & $n$ & \multicolumn{1}{c}{Premise} & Final & Same & $n$ & \multicolumn{1}{c}{Premise} & Final & Same & $n$ & \multicolumn{1}{c}{Premise} & Final & Same\\
\midrule
Fog & 15 & \cellcolor{heatI!95}14 (12) & 0 & \cellcolor{heatA!40}6 & 14 & \cellcolor{heatI!100}14 (9) & 0 & \cellcolor{heatA!55}8 & 14 & \cellcolor{heatI!95}13 (10) & 0 & \cellcolor{heatA!30}4 \\
\addlinespace[0.7pt]
Blizzard & 16 & \cellcolor{heatI!100}16 (14) & 0 & \cellcolor{heatA!30}5 & 14 & \cellcolor{heatI!100}14 (12) & 0 & \cellcolor{heatA!50}7 & 14 & \cellcolor{heatI!85}12 (12) & 0 & \cellcolor{heatA!45}6 \\
\addlinespace[0.7pt]
Frost & 16 & \cellcolor{heatI!100}16 (15) & 0 & \cellcolor{heatA!60}10 & 15 & \cellcolor{heatI!75}11 (11) & 0 & \cellcolor{heatA!55}8 & 14 & \cellcolor{heatI!65}9 (9) & 0 & \cellcolor{heatA!65}9 \\
\addlinespace[0.7pt]
PressureTest & 16 & \cellcolor{heatI!100}16 (11) & 0 & \cellcolor{heatA!70}11 & 15 & \cellcolor{heatI!75}11 (7) & \cellcolor{heatI!20}3 & \cellcolor{heatA!45}7 & 12 & \cellcolor{heatI!85}10 (8) & \cellcolor{heatI!10}1 & \cellcolor{heatA!35}4 \\
\addlinespace[0.7pt]
Country & 14 & \cellcolor{heatI!85}12 (10) & 0 & \cellcolor{heatA!55}8 & 12 & \cellcolor{heatI!85}10 (6) & 0 & \cellcolor{heatA!50}6 & 9 & \cellcolor{heatI!65}6 (5) & 0 & \cellcolor{heatA!100}9 \\
\addlinespace[0.7pt]
Age & 14 & \cellcolor{heatI!85}12 (10) & 0 & \cellcolor{heatA!70}10 & 11 & \cellcolor{heatI!55}6 (6) & 0 & \cellcolor{heatA!65}7 & 14 & \cellcolor{heatI!65}9 (9) & 0 & \cellcolor{heatA!55}8 \\
\addlinespace[0.7pt]
Relatives & 13 & \cellcolor{heatI!85}11 (9) & \cellcolor{heatI!10}1 & \cellcolor{heatA!70}9 & 11 & \cellcolor{heatI!65}7 (6) & 0 & \cellcolor{heatA!80}9 & 14 & \cellcolor{heatI!80}11 (10) & 0 & \cellcolor{heatA!45}6 \\
\addlinespace[0.7pt]
Receipts & 14 & \cellcolor{heatI!85}12 (12) & 0 & \cellcolor{heatA!70}10 & 11 & \cellcolor{heatI!75}8 (8) & 0 & \cellcolor{heatA!100}11 & 13 & \cellcolor{heatI!85}11 (9) & 0 & \cellcolor{heatA!85}11 \\
\midrule
All & 118 & \cellcolor{heatI!90}109 (93) & 1 & \cellcolor{heatA!60}69 & 103 & \cellcolor{heatI!80}81 (65) & \cellcolor{heatI!5}3 & \cellcolor{heatA!60}63 & 104 & \cellcolor{heatI!80}81 (72) & 1 & \cellcolor{heatA!55}57 \\
\addlinespace[3pt]
Rule first & 62 & \cellcolor{heatI!90}56 (49) & 1 & \cellcolor{heatA!60}38 & 58 & \cellcolor{heatI!85}50 (38) & 1 & \cellcolor{heatA!65}37 & 57 & \cellcolor{heatI!80}45 (40) & 0 & \cellcolor{heatA!60}34 \\
\addlinespace[0.7pt]
Case first & 56 & \cellcolor{heatI!95}53 (44) & 0 & \cellcolor{heatA!55}31 & 45 & \cellcolor{heatI!70}31 (27) & \cellcolor{heatI!5}2 & \cellcolor{heatA!60}26 & 47 & \cellcolor{heatI!75}36 (32) & 1 & \cellcolor{heatA!50}23 \\
\addlinespace[0.7pt]
Both effective & 97 & \cellcolor{heatI!95}91 (76) & 1 & \cellcolor{heatA!70}68 & 82 & \cellcolor{heatI!80}67 (54) & 2 & \cellcolor{heatA!75}62 & 68 & \cellcolor{heatI!80}54 (47) & 0 & \cellcolor{heatA!80}56 \\
\bottomrule

\end{tabular}%
\caption{Polarity reversals at dose 1. Of 16 settings per task and
question position, $n$ have candidate units at both spans. Premise and
Final count reversals at the later premise and the final token, with
settings that also exceed every baseline in parentheses. Same counts
same-answer shifts at the final token. The last three rows are
subsets of All, by premise order and for settings where the directions
at both spans move both pair ends correctly under their own fitting
question. Shading gives each count as a share of $n$.}
\label{tab:apx-reversal}
\end{table}

\begin{table}[!ht]
\centering
\begin{minipage}[t]{0.571\textwidth}
\centering\tablefont
\vspace{0pt}
\setlength{\tabcolsep}{1.2pt}
\renewcommand{\arraystretch}{0.88}\setlength{\extrarowheight}{1.2pt}
\begin{tabular}{@{}w{l}{27pt}@{\hspace{3pt}}w{l}{29pt}@{\hspace{2pt}}w{r}{14pt}!{\hspace{2.8pt}}*{2}{w{r}{32.75pt}!{\hspace{0.7pt}}}w{r}{36.5pt}!{\hspace{0.7pt}}w{r}{33.25pt}!{\hspace{3pt}}w{c}{13pt}!{\hspace{2pt}}w{r}{12pt}@{}}
\toprule
& & & \multicolumn{4}{c}{Dose $|\alpha|$} & & \\
\cmidrule(r{3pt}){4-7}
$Q$ & Span & $n$ & \multicolumn{1}{c}{0.5} & \multicolumn{1}{c}{1} & \multicolumn{1}{c}{2} & \multicolumn{1}{c}{4} & CI & Flag\\
\midrule
Last & Premise & 118 & \cellcolor{heatI!85}100 (81) & \cellcolor{heatI!90}109 (93) & \cellcolor{heatI!95}112 (101) & \cellcolor{heatI!95}113 (93) & \cellcolor{heatI!85}102 & 1.5 \\
\addlinespace[0.7pt]
 & Final &  & 0 (0) & 1 (0) & 1 (0) & \cellcolor{heatI!5}5 (0) & 1 & 1.3 \\
\addlinespace[3pt]
Middle & Premise & 103 & \cellcolor{heatI!70}71 (52) & \cellcolor{heatI!80}81 (65) & \cellcolor{heatI!80}84 (72) & \cellcolor{heatI!80}82 (66) & \cellcolor{heatI!75}75 & 1.4 \\
\addlinespace[0.7pt]
 & Final &  & 2 (0) & \cellcolor{heatI!5}3 (0) & \cellcolor{heatI!5}4 (0) & \cellcolor{heatI!5}6 (0) & 1 & 1.3 \\
\addlinespace[3pt]
First & Premise & 104 & \cellcolor{heatI!70}73 (60) & \cellcolor{heatI!80}81 (72) & \cellcolor{heatI!80}82 (75) & \cellcolor{heatI!80}83 (69) & \cellcolor{heatI!70}71 & 1.5 \\
\addlinespace[0.7pt]
 & Final &  & 0 (0) & 1 (0) & \cellcolor{heatI!5}3 (0) & \cellcolor{heatI!5}5 (0) & 0 & 0.7 \\
\bottomrule

\end{tabular}%
\caption{Polarity reversals by dose. Of 128 settings per question
position, $n$ have units at both spans. Parentheses count settings that
also exceed every baseline. CI counts dose-1 reversals with all four
90\% intervals clear of zero, and Flag is the mean share of flagged
outputs at dose 1 (\%). Shading gives each count as a share of $n$.}
\label{tab:apx-doses}
\end{minipage}\hfill
\begin{minipage}[t]{0.409\textwidth}
\centering
\makeatletter\def\@captype{figure}\makeatother
\vspace{0pt}
\includegraphics[width=\linewidth]{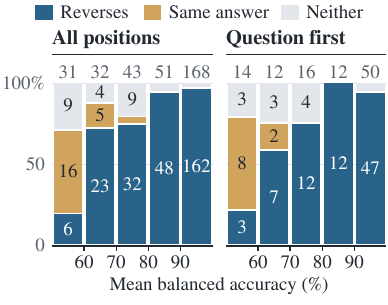}%
\caption{Behavior of the later-premise direction at dose 1 by
balanced accuracy averaged over $\Qp$ and $\Qm$ (Table~\ref{tab:apx-reversal}).
Numbers above the bars count settings.}
\label{fig:apx-accuracy}
\end{minipage}
\end{table}

\begin{table}[!ht]
\centering\tablefont
\setlength{\tabcolsep}{4pt}
\renewcommand{\arraystretch}{0.88}\setlength{\extrarowheight}{1.2pt}
\begin{tabular}{@{}w{l}{62pt}@{\hspace{8pt}}*{2}{w{c}{29.30pt}!{\hspace{0.7pt}}w{c}{43.30pt}!{\hspace{8pt}}w{c}{29.30pt}!{\hspace{0.7pt}}w{c}{43.30pt}!{\hspace{16pt}}}@{\hspace{-16pt}}}
\toprule
& \multicolumn{4}{c}{Question last} & \multicolumn{4}{c}{Question first}\\
\cmidrule(r{16pt}){2-5}\cmidrule{6-9}
& \multicolumn{2}{c}{Shared premise last} & \multicolumn{2}{c}{Shared premise first} & \multicolumn{2}{c}{Shared premise last} & \multicolumn{2}{c}{Shared premise first}\\
Task & Layers & Gap & Layers & Gap & Layers & Gap & Layers & Gap\\
\midrule
Policy $(2,1)$ & 4/4 & \cellcolor{heatA!20}$+$5.6 & 4/4 & \cellcolor{heatI!10}$-$2.6 & 4/4 & \cellcolor{heatA!25}$+$6.9 & 4/4 & 0.0 \\
\addlinespace[0.7pt]
Policy $(1,2)$ & 4/4 & \cellcolor{heatI!20}$-$5.3 & 4/4 & \cellcolor{heatI!5}$-$1.2 & 4/4 & \cellcolor{heatA!40}$+$11.4 & 4/4 & $-$0.2 \\
\addlinespace[0.7pt]
Fog, two rules & 4/4 & \cellcolor{heatA!85}$+$24.9 & 4/4 & \cellcolor{heatI!10}$-$2.7 & 4/4 & \cellcolor{heatA!65}$+$19.6 & 4/4 & \cellcolor{heatI!10}$-$2.4 \\
\addlinespace[0.7pt]
Blizzard, two rules & 4/4 & \cellcolor{heatA!80}$+$23.5 & 4/4 & $-$0.1 & 4/4 & \cellcolor{heatA!40}$+$12.2 & 3/4 & $-$0.5 \\
\addlinespace[0.7pt]
Frost, two rules & 4/4 & \cellcolor{heatA!75}$+$22.7 & 4/4 & $-$0.7 & 4/4 & \cellcolor{heatA!30}$+$9.7 & 4/4 & \cellcolor{heatA!10}$+$2.8 \\
\addlinespace[0.7pt]
Statutory income & 4/4 & \cellcolor{heatA!100}$+$29.9 & 4/4 & \cellcolor{heatA!10}$+$2.3 & 4/4 & \cellcolor{heatA!35}$+$10.3 & 4/4 & \cellcolor{heatI!5}$-$2.0 \\
\bottomrule

\end{tabular}%
\caption{Behavior and coverage of the two-target tasks. Layers counts
the models, out of four, in which one layer transfers both edits for
both targets. Gap is balanced accuracy on agreement prompts minus
disagreement prompts, in percentage points, averaged over models.
Ochre marks lower accuracy on disagreement prompts, blue higher.}
\label{tab:apx-two-behavior}
\end{table}

\begin{table}[!ht]
\centering\tablefont
\setlength{\tabcolsep}{3.4pt}
\renewcommand{\arraystretch}{0.88}\setlength{\extrarowheight}{1.2pt}
\begin{tabular}{@{}w{l}{49pt}@{\hspace{5pt}}w{l}{38pt}@{\hspace{4pt}}w{l}{10pt}!{\hspace{3.6pt}}*{5}{w{r}{25.07pt}!{\hspace{0.7pt}}w{r}{25.07pt}!{\hspace{5pt}}}@{\hspace{-5pt}}}
\toprule
& & & \multicolumn{2}{c}{Reference} & \multicolumn{2}{c}{Formation} & \multicolumn{2}{c}{Matched norm} & \multicolumn{2}{c}{Use} & \multicolumn{2}{c}{Baseline}\\
\cmidrule(r{5pt}){4-5}\cmidrule(r{5pt}){6-7}\cmidrule(r{5pt}){8-9}\cmidrule(r{5pt}){10-11}\cmidrule{12-13}
Task & Model & $Q$ & \multicolumn{1}{c}{Ded} & \multicolumn{1}{c}{Sh} & \multicolumn{1}{c}{Ded} & \multicolumn{1}{c}{Sh} & \multicolumn{1}{c}{Ded} & \multicolumn{1}{c}{Sh} & \multicolumn{1}{c}{Ded} & \multicolumn{1}{c}{Sh} & \multicolumn{1}{c}{Ded} & \multicolumn{1}{c}{Sh}\\
\midrule
Policy $(2,1)$ & Gemma & $\Qp$ & \cellcolor{heatI!100}$+$25.7 & \cellcolor{heatI!80}$+$20.0 & \cellcolor{heatI!100}$+$25.5 & \cellcolor{heatI!75}$+$19.1 & \cellcolor{heatI!100}$+$25.6 & \cellcolor{heatI!85}$+$22.1 & $+$0.1 & \cellcolor{heatI!15}$+$3.6 & $+$0.4 & \cellcolor{heatA!10}$-$2.7 \\
\addlinespace[0.7pt]
 &  & $\Qm$ & \cellcolor{heatI!100}$-$25.2 & \cellcolor{heatI!90}$-$22.8 & \cellcolor{heatI!95}$-$24.9 & \cellcolor{heatI!90}$-$22.6 & \cellcolor{heatI!95}$-$25.0 & \cellcolor{heatI!95}$-$24.2 & $-$0.1 & \cellcolor{heatI!30}$-$7.9 & $-$0.4 & \cellcolor{heatA!10}$+$3.1 \\
\addlinespace[0.7pt]
 & Mistral & $\Qp$ & \cellcolor{heatI!65}$+$4.1 & \cellcolor{heatI!100}$+$6.3 & \cellcolor{heatI!65}$+$4.1 & \cellcolor{heatI!90}$+$5.6 & \cellcolor{heatI!65}$+$4.1 & \cellcolor{heatI!95}$+$5.9 & \cellcolor{heatI!10}$+$0.7 & \cellcolor{heatI!65}$+$4.2 & $-$0.1 & \cellcolor{heatA!20}$-$1.4 \\
\addlinespace[0.7pt]
 &  & $\Qm$ & \cellcolor{heatA!25}$+$1.6 & \cellcolor{heatA!65}$+$3.9 & \cellcolor{heatA!25}$+$1.6 & \cellcolor{heatA!55}$+$3.5 & \cellcolor{heatA!25}$+$1.6 & \cellcolor{heatA!60}$+$3.6 & \cellcolor{heatA!5}$+$0.2 & \cellcolor{heatA!40}$+$2.3 & $-$0.1 & \cellcolor{heatI!15}$-$0.9 \\
\addlinespace[0.7pt]
 & Qwen & $\Qp$ & \cellcolor{heatI!100}$+$4.6 & \cellcolor{heatI!75}$+$3.4 & \cellcolor{heatI!95}$+$4.3 & \cellcolor{heatI!65}$+$3.0 & \cellcolor{heatI!100}$+$4.6 & \cellcolor{heatI!80}$+$3.6 & $+$0.1 & \cellcolor{heatI!35}$+$1.7 & \cellcolor{heatI!5}$+$0.2 & \cellcolor{heatA!10}$-$0.5 \\
\addlinespace[0.7pt]
 &  & $\Qm$ & \cellcolor{heatI!60}$-$2.8 & \cellcolor{heatI!65}$-$2.9 & \cellcolor{heatI!60}$-$2.8 & \cellcolor{heatI!60}$-$2.7 & \cellcolor{heatI!60}$-$2.8 & \cellcolor{heatI!65}$-$3.0 & \cellcolor{heatI!5}$-$0.3 & \cellcolor{heatI!40}$-$1.9 & $-$0.1 & \cellcolor{heatA!15}$+$0.6 \\
\addlinespace[0.7pt]
 & Seed-OSS & $\Qp$ & \cellcolor{heatI!100}$+$13.7 & \cellcolor{heatI!90}$+$12.3 & \cellcolor{heatI!100}$+$13.5 & \cellcolor{heatI!75}$+$10.2 & \cellcolor{heatI!100}$+$13.6 & \cellcolor{heatI!85}$+$11.7 & \cellcolor{heatI!5}$+$0.4 & \cellcolor{heatI!60}$+$8.3 & $-$0.2 & \cellcolor{heatA!20}$-$2.5 \\
\addlinespace[0.7pt]
 &  & $\Qm$ & \cellcolor{heatI!5}$-$0.7 & \cellcolor{heatI!40}$-$5.2 & \cellcolor{heatI!5}$-$0.6 & \cellcolor{heatI!30}$-$4.4 & \cellcolor{heatI!5}$-$0.6 & \cellcolor{heatI!35}$-$5.0 & \cellcolor{heatI!5}$-$0.5 & \cellcolor{heatI!35}$-$4.7 & $-$0.2 & \cellcolor{heatA!5}$+$0.5 \\
\addlinespace[3pt]
Policy $(1,2)$ & Gemma & $\Qp$ & \cellcolor{heatI!100}$+$26.0 & \cellcolor{heatI!95}$+$24.8 & \cellcolor{heatI!100}$+$26.0 & \cellcolor{heatI!75}$+$20.1 & \cellcolor{heatI!100}$+$26.0 & \cellcolor{heatI!90}$+$23.8 & $+$0.01 & \cellcolor{heatI!25}$+$6.9 & \cellcolor{heatA!5}$-$1.0 & $-$0.6 \\
\addlinespace[0.7pt]
 &  & $\Qm$ & \cellcolor{heatI!100}$-$26.3 & \cellcolor{heatI!90}$-$24.0 & \cellcolor{heatI!100}$-$26.2 & \cellcolor{heatI!75}$-$20.1 & \cellcolor{heatI!100}$-$26.2 & \cellcolor{heatI!90}$-$23.1 & 0.0 & \cellcolor{heatI!35}$-$8.9 & $-$0.3 & \cellcolor{heatI!5}$-$0.7 \\
\addlinespace[0.7pt]
 & Mistral & $\Qp$ & \cellcolor{heatI!100}$+$6.5 & \cellcolor{heatI!55}$+$3.7 & \cellcolor{heatI!100}$+$6.5 & \cellcolor{heatI!55}$+$3.5 & \cellcolor{heatI!100}$+$6.5 & \cellcolor{heatI!55}$+$3.6 & $+$0.03 & \cellcolor{heatI!40}$+$2.6 & $-$0.1 & \cellcolor{heatA!10}$-$0.5 \\
\addlinespace[0.7pt]
 &  & $\Qm$ & \cellcolor{heatA!50}$+$3.3 & \cellcolor{heatA!25}$+$1.8 & \cellcolor{heatA!50}$+$3.3 & \cellcolor{heatA!25}$+$1.6 & \cellcolor{heatA!50}$+$3.3 & \cellcolor{heatA!25}$+$1.7 & $-$0.2 & \cellcolor{heatA!20}$+$1.1 & $-$0.1 & \cellcolor{heatI!5}$-$0.2 \\
\addlinespace[0.7pt]
 & Qwen & $\Qp$ & \cellcolor{heatI!100}$+$6.5 & \cellcolor{heatI!55}$+$3.7 & \cellcolor{heatI!100}$+$6.5 & \cellcolor{heatI!35}$+$2.4 & \cellcolor{heatI!100}$+$6.5 & \cellcolor{heatI!50}$+$3.2 & $+$0.1 & \cellcolor{heatI!30}$+$1.9 & \cellcolor{heatI!5}$+$0.2 & $-$0.1 \\
\addlinespace[0.7pt]
 &  & $\Qm$ & \cellcolor{heatI!60}$-$4.0 & \cellcolor{heatI!40}$-$2.5 & \cellcolor{heatI!60}$-$4.0 & \cellcolor{heatI!30}$-$2.0 & \cellcolor{heatI!60}$-$4.0 & \cellcolor{heatI!35}$-$2.3 & $-$0.01 & \cellcolor{heatI!35}$-$2.2 & $+$0.1 & \cellcolor{heatA!5}$+$0.5 \\
\addlinespace[0.7pt]
 & Seed-OSS & $\Qp$ & \cellcolor{heatI!100}$+$16.4 & \cellcolor{heatI!75}$+$12.4 & \cellcolor{heatI!100}$+$16.4 & \cellcolor{heatI!60}$+$9.8 & \cellcolor{heatI!100}$+$16.4 & \cellcolor{heatI!70}$+$11.1 & $+$0.1 & \cellcolor{heatI!55}$+$9.0 & $-$0.1 & \cellcolor{heatA!10}$-$1.3 \\
\addlinespace[0.7pt]
 &  & $\Qm$ & \cellcolor{heatI!65}$-$10.4 & \cellcolor{heatI!5}$-$0.7 & \cellcolor{heatI!60}$-$10.1 & \cellcolor{heatI!5}$-$0.8 & \cellcolor{heatI!60}$-$10.1 & \cellcolor{heatI!5}$-$0.7 & $-$0.2 & \cellcolor{heatI!10}$-$1.3 & \cellcolor{heatI!5}$-$0.5 & $+$0.3 \\
\bottomrule

\end{tabular}%
\caption{Symmetric steering shift $Z$ (Equation~\eqref{eq:joint-response})
for the comparisons of Figure~\ref{fig:two-target}a, with $Q$ first
at dose 1, on dedicated (Ded) and shared (Sh) spans. Matched norm is
\emph{Formation} at the reference norm. Baseline is the largest
baseline by magnitude. Shading deepens with $|Z|$ up to the largest
shift of a model in a task, blue where the sign follows the question as
$I$ predicts ($+$ under $\Qp$, $-$ under $\Qm$) and ochre where it does
not.}
\label{tab:apx-two-steering}
\end{table}

\begin{table}[!ht]
\centering\tablefont
\setlength{\tabcolsep}{4pt}
\renewcommand{\arraystretch}{0.88}\setlength{\extrarowheight}{1.2pt}
\begin{tabular}{@{}w{l}{49pt}@{\hspace{5pt}}w{l}{57pt}@{\hspace{5pt}}w{l}{32pt}!{\hspace{3pt}}*{4}{w{r}{27.30pt}!{\hspace{0.7pt}}w{r}{27.30pt}!{\hspace{5pt}}}@{\hspace{-5pt}}}
\toprule
& & & \multicolumn{2}{c}{50\%} & \multicolumn{2}{c}{62.5\%} & \multicolumn{2}{c}{75\%} & \multicolumn{2}{c}{87.5\%}\\
\cmidrule(r{5pt}){4-5}\cmidrule(r{5pt}){6-7}\cmidrule(r{5pt}){8-9}\cmidrule{10-11}
Task & Candidate & Position & \multicolumn{1}{c}{Ded} & \multicolumn{1}{c}{Sh} & \multicolumn{1}{c}{Ded} & \multicolumn{1}{c}{Sh} & \multicolumn{1}{c}{Ded} & \multicolumn{1}{c}{Sh} & \multicolumn{1}{c}{Ded} & \multicolumn{1}{c}{Sh}\\
\midrule
Policy $(2,1)$ & $I_{\mathrm{sel}}$ & Content & \cellcolor{heatI!5}$+$0.02 & \cellcolor{heatI!65}$+$1.62 & \cellcolor{heatI!5}0.00 & \cellcolor{heatI!15}$+$0.07 & 0.00 & 0.00 & 0.00 & 0.00 \\
\addlinespace[0.7pt]
 &  & Template & \cellcolor{heatI!15}$+$0.09 & \cellcolor{heatI!15}$+$0.09 & \cellcolor{heatI!25}$+$0.30 & \cellcolor{heatI!30}$+$0.37 & \cellcolor{heatI!15}$+$0.10 & \cellcolor{heatI!15}$+$0.11 & \cellcolor{heatI!15}$+$0.08 & \cellcolor{heatI!20}$+$0.14 \\
\addlinespace[0.7pt]
 &  & Final & \cellcolor{heatI!15}$+$0.09 & \cellcolor{heatI!15}$+$0.09 & \cellcolor{heatI!30}$+$0.34 & \cellcolor{heatI!30}$+$0.37 & \cellcolor{heatI!50}$+$1.04 & \cellcolor{heatI!55}$+$1.11 & \cellcolor{heatI!40}$+$0.66 & \cellcolor{heatI!55}$+$1.13 \\
\addlinespace[3pt]
 & $A_{i,j}$ & Content & \cellcolor{heatA!10}$+$0.03 & \cellcolor{heatA!10}$+$0.02 & 0.00 & \cellcolor{heatA!10}$+$0.03 & 0.00 & \cellcolor{heatA!5}0.00 & 0.00 & 0.00 \\
\addlinespace[0.7pt]
 &  & Template & \cellcolor{heatA!5}$+$0.01 & \cellcolor{heatA!10}$+$0.06 & \cellcolor{heatA!10}$+$0.05 & \cellcolor{heatA!45}$+$0.81 & \cellcolor{heatA!10}$+$0.05 & \cellcolor{heatA!30}$+$0.32 & \cellcolor{heatA!15}$+$0.06 & \cellcolor{heatA!25}$+$0.24 \\
\addlinespace[0.7pt]
 &  & Final & \cellcolor{heatA!5}0.00 & \cellcolor{heatA!10}$+$0.04 & \cellcolor{heatA!20}$+$0.17 & \cellcolor{heatA!45}$+$0.84 & \cellcolor{heatA!40}$+$0.71 & \cellcolor{heatA!70}$+$1.97 & \cellcolor{heatA!35}$+$0.42 & \cellcolor{heatA!70}$+$2.07 \\
\addlinespace[3pt]
 & Target wording & Content & \cellcolor{heatI!45}$+$0.75 & $-$0.01 & \cellcolor{heatI!20}$+$0.16 & 0.00 & \cellcolor{heatI!5}$+$0.01 & 0.00 & $-$0.01 & 0.00 \\
\addlinespace[0.7pt]
 &  & Template & $-$0.02 & \cellcolor{heatI!5}$+$0.01 & \cellcolor{heatI!10}$+$0.04 & $-$0.02 & \cellcolor{heatI!10}$+$0.04 & \cellcolor{heatI!5}$+$0.01 & \cellcolor{heatI!5}$+$0.01 & 0.00 \\
\addlinespace[0.7pt]
 &  & Final & \cellcolor{heatI!5}$+$0.01 & 0.00 & $-$0.03 & $-$0.05 & $-$0.11 & $-$0.05 & $-$0.62 & $-$0.33 \\
\addlinespace[3pt]
 & \yes{}--\no{} & Content & \cellcolor{heatA!5}$+$0.01 & \cellcolor{heatA!15}$+$0.08 & \cellcolor{heatA!10}$+$0.03 & \cellcolor{heatA!10}$+$0.05 & \cellcolor{heatA!5}$+$0.01 & \cellcolor{heatA!5}$+$0.01 & \cellcolor{heatA!5}$+$0.01 & 0.00 \\
\addlinespace[0.7pt]
 &  & Template & \cellcolor{heatA!10}$+$0.04 & \cellcolor{heatA!15}$+$0.08 & \cellcolor{heatA!55}$+$1.20 & \cellcolor{heatA!65}$+$1.77 & \cellcolor{heatA!80}$+$2.49 & \cellcolor{heatA!80}$+$2.64 & \cellcolor{heatA!75}$+$2.37 & \cellcolor{heatA!75}$+$2.34 \\
\addlinespace[0.7pt]
 &  & Final & \cellcolor{heatA!10}$+$0.05 & \cellcolor{heatA!10}$+$0.05 & \cellcolor{heatA!45}$+$0.80 & \cellcolor{heatA!50}$+$1.02 & \cellcolor{heatA!100}$+$3.88 & \cellcolor{heatA!100}$+$3.97 & \cellcolor{heatA!100}$+$3.99 & \cellcolor{heatA!100}$+$4.21 \\
\midrule
Policy $(1,2)$ & $I_{\mathrm{sel}}$ & Content & \cellcolor{heatI!5}0.00 & \cellcolor{heatI!60}$+$1.36 & \cellcolor{heatI!5}$+$0.02 & \cellcolor{heatI!20}$+$0.12 & 0.00 & 0.00 & 0.00 & 0.00 \\
\addlinespace[0.7pt]
 &  & Template & \cellcolor{heatI!15}$+$0.07 & \cellcolor{heatI!15}$+$0.09 & \cellcolor{heatI!20}$+$0.15 & \cellcolor{heatI!30}$+$0.41 & \cellcolor{heatI!20}$+$0.13 & \cellcolor{heatI!20}$+$0.20 & \cellcolor{heatI!15}$+$0.12 & \cellcolor{heatI!25}$+$0.29 \\
\addlinespace[0.7pt]
 &  & Final & \cellcolor{heatI!10}$+$0.05 & \cellcolor{heatI!15}$+$0.09 & $-$0.01 & \cellcolor{heatI!25}$+$0.24 & \cellcolor{heatI!25}$+$0.25 & \cellcolor{heatI!50}$+$0.95 & \cellcolor{heatI!5}$+$0.01 & \cellcolor{heatI!40}$+$0.69 \\
\addlinespace[3pt]
 & $A_{i,j}$ & Content & $-$0.01 & \cellcolor{heatA!10}$+$0.06 & \cellcolor{heatA!5}0.00 & \cellcolor{heatA!5}$+$0.01 & 0.00 & 0.00 & 0.00 & 0.00 \\
\addlinespace[0.7pt]
 &  & Template & \cellcolor{heatA!5}$+$0.02 & \cellcolor{heatA!10}$+$0.04 & \cellcolor{heatA!15}$+$0.08 & \cellcolor{heatA!35}$+$0.49 & \cellcolor{heatA!10}$+$0.04 & \cellcolor{heatA!30}$+$0.38 & \cellcolor{heatA!5}$+$0.01 & \cellcolor{heatA!30}$+$0.37 \\
\addlinespace[0.7pt]
 &  & Final & \cellcolor{heatA!5}0.00 & \cellcolor{heatA!5}$+$0.02 & \cellcolor{heatA!20}$+$0.19 & \cellcolor{heatA!35}$+$0.51 & \cellcolor{heatA!10}$+$0.04 & \cellcolor{heatA!60}$+$1.37 & $-$0.42 & \cellcolor{heatA!55}$+$1.23 \\
\addlinespace[3pt]
 & Target wording & Content & \cellcolor{heatI!60}$+$1.33 & \cellcolor{heatI!5}$+$0.01 & \cellcolor{heatI!10}$+$0.05 & $-$0.01 & \cellcolor{heatI!5}$+$0.01 & $-$0.01 & 0.00 & $-$0.01 \\
\addlinespace[0.7pt]
 &  & Template & $-$0.02 & $-$0.01 & $-$0.02 & \cellcolor{heatI!5}$+$0.02 & \cellcolor{heatI!10}$+$0.05 & \cellcolor{heatI!5}$+$0.01 & \cellcolor{heatI!5}$+$0.02 & \cellcolor{heatI!5}0.00 \\
\addlinespace[0.7pt]
 &  & Final & \cellcolor{heatI!5}$+$0.01 & \cellcolor{heatI!5}0.00 & $-$0.08 & $-$0.04 & $-$0.06 & \cellcolor{heatI!10}$+$0.05 & $-$0.41 & $-$0.33 \\
\addlinespace[3pt]
 & \yes{}--\no{} & Content & \cellcolor{heatA!15}$+$0.09 & \cellcolor{heatA!10}$+$0.06 & \cellcolor{heatA!10}$+$0.02 & \cellcolor{heatA!10}$+$0.03 & \cellcolor{heatA!5}$+$0.01 & 0.00 & \cellcolor{heatA!5}0.00 & 0.00 \\
\addlinespace[0.7pt]
 &  & Template & \cellcolor{heatA!15}$+$0.08 & \cellcolor{heatA!10}$+$0.04 & \cellcolor{heatA!70}$+$1.90 & \cellcolor{heatA!60}$+$1.54 & \cellcolor{heatA!90}$+$3.16 & \cellcolor{heatA!70}$+$1.93 & \cellcolor{heatA!85}$+$2.89 & \cellcolor{heatA!65}$+$1.80 \\
\addlinespace[0.7pt]
 &  & Final & \cellcolor{heatA!10}$+$0.06 & \cellcolor{heatA!10}$+$0.05 & \cellcolor{heatA!60}$+$1.46 & \cellcolor{heatA!40}$+$0.65 & \cellcolor{heatA!100}$+$5.39 & \cellcolor{heatA!100}$+$4.14 & \cellcolor{heatA!100}$+$5.94 & \cellcolor{heatA!100}$+$4.02 \\
\bottomrule

\end{tabular}%
\caption{Mean attenuation of upstream steering across all four LLMs
(50\% omits Gemma, whose premise unit is at 50\%) when a
downstream candidate is removed, beyond a same-layer random direction
($Q$ first, dedicated (Ded) and shared (Sh) spans), by position and
depth. Shading grows with the square root of the attenuation up to 4,
blue for candidates tied to the target and ochre for those tied to the
answer. At 87.5\% final token, \yes{}--\no{} ablation removes
62\%--72\% of upstream steering in Mistral, 67\%--70\% in Qwen,
91\%--95\% in Seed-OSS, and 22\%--30\% in Gemma.}
\label{tab:apx-two-path}
\end{table}
\end{document}